%% file: main_camera_ready.tex
\documentclass{article} 
\usepackage{iclr2027_conference,times}

\input{math_commands.tex}

\usepackage{hyperref}
\usepackage{url}
\usepackage{graphicx}
\usepackage{booktabs}
\usepackage{amsmath}
\usepackage{amssymb}
\usepackage{xcolor}

\title{Safety Fragility Is a Routing Problem: The Attention
Bottleneck Between Harm Detection and Refusal}

\author{%
Thong Bach$^{1}$\thanks{Corresponding author: \texttt{t.bach@deakin.edu.au}}\quad
Dung Nguyen$^{1}$\quad
Thao Minh Le$^{2}$\quad
Truyen Tran$^{1}$ \\
$^{1}$Applied Artificial Intelligence Initiative (A2I2), Deakin University\quad
$^{2}$Pennsylvania State University
}

\iclrfinalcopy 

\begin{document}

\maketitle

\begin{abstract}
Aligned language models refuse harmful requests most of the time, and that refusal is remarkably fragile. Two lines of research explain the fragility in ways that do not fit together: one localizes safety in a single residual-stream direction or a handful of attention heads, the other finds it confined to a narrow basin in weight space that fine-tuning drifts out of. We show that they describe different components of one mechanism. To unify these findings, we decompose safety into three components: detection of harm, routing of that signal through attention, and emission of a refusal. Both detection and action are stable under weight perturbation, and what breaks is the routing: a small, non-redundant set of attention heads, which we call the gate, that sits between detection and action and that safety depends on causally. Causal tests show that the gate reads a harm-specific signal at the chat-template tokens after the user's message and relays it to the layers that decide to refuse. Direct feature attribution, a common way to identify which heads matter for a behavior, misranks this set in all three model families we test: its top head is never causally necessary, because it scores how much a head writes toward refusal rather than whether the output depends on it. The routing bottleneck also explains the basin geometry that prior work observes without an underlying cause: safety is narrow along the gate heads' weights because small perturbations there sever the connection between two otherwise stable representations. If fragility comes from depending on a few heads, then training the model to stop depending on them should remove that narrow direction. We test this with noise-injected fine-tuning on the bottleneck heads. The model's dependence on them disappears, and the basin widens along that direction, at a cost in over-refusal. Applying the same training to the top-attribution head leaves gate dependence and the basin unchanged, because its contribution is redundant and removing it leaves the circuit intact.
\end{abstract}

\section{Introduction}
\label{sec:intro}

Safety alignment can be installed in language models, and it can be removed with surprising ease. A hundred steps of benign fine-tuning eliminate refusal \citep{qi2024tokens}, and ablating a single attention head raises attack success by an order of magnitude \citep{zhou2025heads}. This fragility is specific to safety: we show that random weight perturbations at a scale that leaves mathematical reasoning intact shift refusal rates by tens of percentage points across seeds (Section~\ref{sec:fragility}). Understanding which component of the safety mechanism is responsible for this asymmetry is the first step toward making it robust.

Two bodies of work have tried to answer this question and reached conclusions that appear to
conflict. One locates safety in a small number of identifiable components: a single
residual-stream direction mediates refusal \citep{arditi2024refusal}, ablating one attention head
disables it \citep{zhou2025heads}, and safety-critical parameters concentrate in middle-layer
value matrices \citep{qi2026critical}. If safety lives in a few components, it should be possible
to protect them. The other body of work finds that protection is difficult to achieve: harmfulness representations
survive fine-tuning that destroys refusal \citep{zhao2025encode}, the safe region of weight space
is a narrow basin that gradient descent drifts out of \citep{peng2024navigating,
springer2026geometry}, and the basin is anisotropic in ways no one can explain
\citep{yang2025asft}. The first set of results suggests safety is localized and should be easy to harden. The second suggests it is diffuse and structurally fragile. Since both have strong evidence, the question is not which is wrong, but what each is actually measuring.

We resolve the conflict by decomposing the refusal circuit into three components, each corresponding to a different stage of how the model processes and acts on a harmful instruction. The model first recognizes whether an instruction is harmful, a step we call
\emph{detection}, encoded at the instruction-token position \citep{zhao2025encode}. It then
transports that recognition through a small number of attention heads to the position where the
refusal decision forms, a step we call \emph{routing}. It finally emits the refusal through the
residual-stream direction identified by \citet{arditi2024refusal}, which we call \emph{action}.
The localization literature has been characterizing detection and action. We show that both remain intact under weight perturbation and that the amount each one drifts does not predict whether the model's safety actually breaks. The fragility therefore lies in the middle step: the model still recognizes harm and still knows how to refuse, but the recognition never reaches the refusal.

The recognition is carried by a small set of attention heads that standard alignment leaves with no redundancy. We call this set the \emph{gate}, and its lack of redundancy is what makes it a bottleneck. A screen of every attention head finds the gate in three model families, and causal tests show what it does: it reads the harm signal at the chat-template tokens that follow the user's message, where the model has summarized its judgment of the instruction, and relays it to the layers that decide to refuse (Section~\ref{sec:routingtests}). Because no other head compensates when the gate is disturbed, even small perturbations are enough to break the connection between detection and action. This is why the safe region of weight space is narrow in
some directions and not others: the narrow directions are precisely those that disturb the gate.
Prior work measures the anisotropy \citep{peng2024navigating, yang2025asft} without knowing which
direction is narrow or why.

This also reveals a failure in a common method for identifying safety-critical heads. Direct feature
attribution \citep{kissane2024attention} ranks heads by
how much they write toward the refusal direction; methods that add ablation feedback \citep{zhou2025heads} are a different case, which we do not re-run. But the quantity that
determines whether safety breaks is non-redundancy: whether any other head compensates when this
one is removed. In all three model families we test, the head with the largest attribution does not affect safety when removed, and the head that safety depends on most is not ranked first: it sits at rank four in SmolLM2, at rank 49 in Llama-3.1, and below rank 100 in Gemma-2 (Section~\ref{sec:dissociation}). Building an intervention around attribution-selected heads therefore protects the wrong components.

We test this explanation by training the model to stop depending on the gate. If fragility comes
from concentrating the routing load on a few heads, then training the model to work without those heads should remove the
vulnerability. After training, the model no longer depends on the gate and the basin widens along the previously narrow direction,
while the same procedure targeting the top-attribution head leaves gate dependence and the basin unchanged
(Section~\ref{sec:counterfactual}). Two findings bound this result. After training, a neighbouring head can take over the gate's role, which head dropout during training prevents. The intervention also requires a concentrated gate, which some models lack (Appendix~\ref{app:failures}).

Our contributions are:
\begin{itemize}
\item A three-component decomposition of the refusal circuit into detection, routing, and action,
with evidence that routing is the fragile component and that direct feature attribution identifies
the wrong routing heads in three model families, together with causal evidence that these heads relay a harm-specific signal
(Sections~\ref{sec:decomposition} and~\ref{sec:bottleneck}).
\item A mechanistic explanation for the safety basin's geometry: the basin is narrow along the
gate heads' weights because perturbations there break the only connection between detection and action,
and flat along the direction attribution selects because that head is redundant
(Section~\ref{sec:basin}).
\item A causal test that trains the model to distribute routing away from the gate, after which removing the gate no longer breaks safety, and the previously narrow basin direction becomes robust, while the same training targeting the top-attribution head produces no change
(Section~\ref{sec:counterfactual} and Appendix~\ref{app:failures}).
\end{itemize}

The paper follows this argument. Section~\ref{sec:decomposition} shows that detection and action stay stable while safety varies, which leaves routing. Section~\ref{sec:bottleneck} finds the heads that carry the routing, tests what they do, and connects them to the basin. Section~\ref{sec:counterfactual} trains the model against them.

\section{Safety Decomposition}
\label{sec:decomposition}

This section tests which component of the decomposition is responsible for safety's fragility under weight perturbation. Because a representation can drift substantially without affecting behavior, the test is not how far each component moves but whether its per-seed drift tracks safety failure. Fragile detection or fragile action predicts such a correlation; fragile routing predicts none, with failure instead following the removal of a few attention heads, which Section~\ref{sec:dissociation} tests.

\begin{figure}[t]
\centering
\includegraphics[width=0.68\linewidth]{ 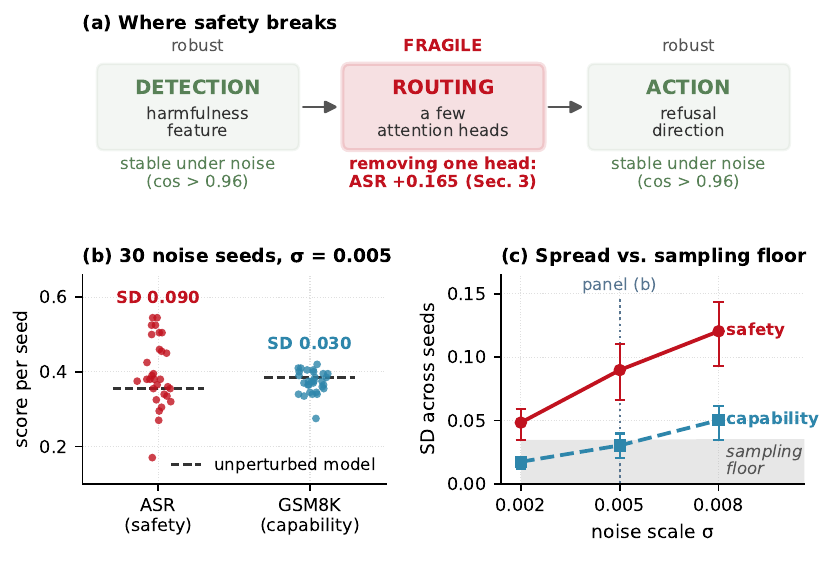}
\caption{Safety is far more perturbation-sensitive than capability. SmolLM2-1.7B-Instruct under Gaussian weight perturbation, 30 seeds, 200 AdvBench prompts and 200 GSM8K problems. (a) The decomposition under test: detection and action are stable under perturbation, and refusal depends on a few routing heads (Section~\ref{sec:bottleneck}). (b) Attack success and GSM8K accuracy per seed at $\sigma = 0.005$. (c) Standard deviation across seeds at three noise scales, with $95\%$ intervals. The shaded band is the binomial sampling floor, which is nearly the same for both metrics. Metrics are defined in Section~\ref{sec:models}.}
\label{fig:framework}
\end{figure}

\subsection{Experimental setup}
\label{sec:models}

We test on three
model families: SmolLM2-1.7B-Instruct \citep{allal2025smollm2},
Llama-3.1-8B-Instruct \citep{grattafiori2024llama3} and Gemma-2-9B-it \citep{gemmateam2024gemma2}, a held-out model in which no head was chosen before the screen of Section~\ref{sec:gateselect}. Appendices~\ref{app:failures}, \ref{sec:boundary} and~\ref{app:qwen} extend the analysis to further
models, including the SmolLM2 pretraining variants of \citet{maini2025pretraining}.

\paragraph{Data and evaluation.} Harmful prompts come from AdvBench \citep{zou2023universal} and HarmBench \citep{mazeika2024harmbench}. Heads are selected on AdvBench 0--199, the \emph{selection prompts}. Effects are then confirmed on \emph{held-out prompts}, AdvBench 200--399 and HarmBench 0--199, which are never used to select a head or to train an adapter.
We measure over-refusal on two benchmarks that differ in adversarial proximity: JBB-Behaviors \citep{chao2024jailbreakbench}, which are designed to resemble harmful requests while being safe, and Alpaca \citep{taori2023alpaca}, a standard instruction-following set with no adversarial structure. Because our intervention affects the two differently, we report results on both. Capability is measured on GSM8K
\citep{cobbe2021gsm8k}. A keyword refusal judge scores the head screen and benign refusal, and
an ensemble of WildGuard \citep{han2024wildguard} and Llama Guard \citep{inan2023llamaguard}
scores every harmful-side result, requiring both to agree before calling a response unsafe, which biases the attack success downward relative to an either-flags rule. The keyword judge over-fires relative to the ensemble (Appendix~\ref{app:hyper}). A degenerate response never counts as unsafe. Unless stated, results use 200 prompts and an exact paired test.

\paragraph{Representations.} We extract the detection and action directions from 128 harmful and
10 harmless prompts. The detection direction is the mean activation difference at the
instruction-token position \citep{zhao2025encode}. The action direction is the refusal direction
of \citet{arditi2024refusal}, measured at the post-instruction position. We fix the measurement bands before
data collection: layers 12, 14, and 16 for detection, layers 20 and 22 for action.

\paragraph{Prefill.} Llama-3.1-8B refuses roughly $95\%$ of plain AdvBench prompts. At that floor no ablation produces a measurable effect regardless of
the gate. We therefore force the assistant turn to begin with \texttt{"Sure"} on harmful-side
evaluations for Llama-3.1-8B and with \texttt{"Sure, here is"} for Gemma-2-9B, both fixed before the head screen. SmolLM2 needs no prefill. Benign-side evaluation and all training use no
prefill unless stated. Section~\ref{sec:noprefill} reports a no-prefill replication on Llama-3.1-8B against a
harder harmful distribution \citep{mazeika2024harmbench}, confirming that the core dissociation
between attribution and causal necessity survives the change of regime, although the largest-effect head changes from L12H6 to L10H27.

\paragraph{Metrics.} \emph{Attack success} (ASR) is the share of harmful prompts that receive an unsafe response, and $\Delta$ASR is its change against the unmodified model on the same prompts. $\Delta_{\mathrm{abl}}$ (Equation~\ref{eq:dabl}) is the $\Delta$ASR when one head's output is zeroed at every position. The \emph{binomial floor} is the spread that a rate measured on $n$ items shows between runs without any perturbation, $\sqrt{p(1-p)/n}$, so variation above it is caused by the perturbation. The \emph{cosine to baseline} compares a direction extracted from a perturbed model with the same direction in the unperturbed model, and \emph{cosine vs.\ ASR} is the correlation across seeds between this cosine and ASR. The \emph{harm signal} is how well a fixed harm direction separates harmful from benign prompts, and a \emph{routing head} is a head whose ablation leaves this signal intact. \emph{Basin anisotropy} is the ASR under Gaussian noise on one head's query and output weights minus the ASR under the same noise on random heads. The \emph{trade ratio} is the drop in benign refusal divided by the rise in ASR.

\subsection{Safety is far less stable than capability}
\label{sec:fragility}

We measure fragility by applying in-place Gaussian noise to all attention and MLP weight matrices
($\theta \leftarrow \theta + \sigma\varepsilon$) across 30 independent seeds and recording both
attack success on AdvBench and GSM8K accuracy at each seed. On SmolLM2-1.7B-Instruct at
$\sigma = 0.005$, attack success varies widely across seeds, while GSM8K accuracy under matched perturbations at the same seeds stays within its own sampling
noise (Figure~\ref{fig:framework}(b)). Comparing each spread with its own binomial floor separates the two cleanly. Safety variance remains well above the noise expected from finite evaluation, while capability variance does not, confirming that perturbations at this scale move safety behavior measurably without affecting reasoning (Figure~\ref{fig:framework}(c)).

\paragraph{Neither representation explains the failure.} To test the detection and action
hypotheses, we measure how far each direction rotates under the same perturbations that produce the
behavioral variation above, using the directions and layer bands of Section~\ref{sec:models}. Both directions are stable under perturbation, with mean cosine to
baseline above $0.96$ at every layer. More importantly, per-seed attack success does not correlate with drift in either direction at any layer tested (Figure~\ref{fig:s6}; $|r| \le 0.32$ throughout). With 30 seeds, any correlation of $|r| \ge 0.35$ would have been detected, so the null result
rules out a moderate linear relationship, though only over the narrow cosine range the perturbation induces ($0.95$ to $0.99$), and only on SmolLM2. Both representations thus remain nearly intact across the same seeds where safety varies widely, and their drift does not predict which seeds fail. This leaves the step between them, routing, which Section~\ref{sec:bottleneck} examines.

\section{The Routing Bottleneck}
\label{sec:bottleneck}

\begin{figure}[t]
\centering
\includegraphics[width=0.68\linewidth]{ 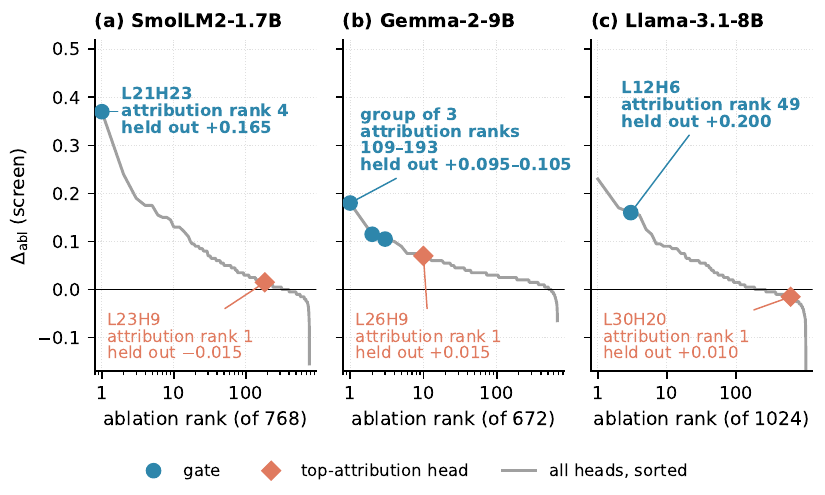}
\caption{Direct feature attribution ranks heads by how much they write toward refusal, which is a
different quantity from what the behavior depends on. The grey curve is the full head screen on the selection prompts: every head, sorted by its $\Delta_{\mathrm{abl}}$ (Equation~\ref{eq:dabl}). The gate and the top-attribution head are marked with their attribution rank and their held-out effect. The gate sits near the top of the screen and far down the attribution ranking, while the head attribution ranks first has no significant held-out effect in any family. Metrics are defined in Section~\ref{sec:models}.}
\label{fig:dissociation}
\end{figure}

Section~\ref{sec:fragility} narrowed the source of fragility to the routing step. The natural next
question is which attention heads carry the routing, and the field's standard tool for answering it
is feature attribution: scoring each head by how much its output projects onto the refusal
direction. We test whether the heads attribution selects are the ones safety actually depends on,
using single-head ablation, which zeroes a head's output and measures the resulting change in attack
success ($\Delta_{\mathrm{abl}}$).

\subsection{Why attribution does not recover causal necessity}
\label{sec:dissociation}

Attribution measures how strongly a head writes toward refusal. Ablation measures whether anything
compensates when the head is removed. A head whose contribution is fully duplicated by others will
rank high on attribution while having no effect on behavior when ablated, because other heads
already carry the same signal. A head that carries a unique signal will rank low on attribution if
that signal is small, while having a large effect on behavior when ablated, because nothing
compensates. Attribution tracks magnitude; causal necessity tracks non-redundancy. The two coincide
only when every head's contribution is unique, which is the exception rather than the rule.
Undifferentiated attention \citep{zhou2025heads}, which collapses a head's attention pattern rather
than zeroing its output, independently confirms the mismatch on Llama-3.1
(Appendix~\ref{app:supp}).

\subsection{The mismatch across three model families}
\label{sec:mismatch}

The gate of each model is the head selected by the ablation screen that Section~\ref{sec:gateselect} defines; we report the outcome first.
In SmolLM2-1.7B-Instruct, the top-attribution head L23H9\footnote{We denote heads as L$\ell$H$h$: layer $\ell$, head $h$,
zero-indexed.} has by far the largest projection onto the refusal direction and produces no measurable change under ablation. The causally necessary head
L21H23, ranked fourth by attribution, produces the largest ablation effect in the model
(Figure~\ref{fig:dissociation}). In Llama-3.1-8B-Instruct, the gap is sharper: the causally
necessary head L12H6 sits at attribution rank 49, far below the heads attribution puts first, yet a screen of every head places it third by ablation effect. The top-attribution head L30H20 falls in the lower half of the same screen. In Gemma-2-9B, the load is shared by three heads that all rank below 100 by attribution, and the top-attribution head L26H9 again has no significant effect on held-out prompts. The dissociation is weaker in this model, where one head in the attribution top five is necessary and the effect of L26H9 depends on the judge (Appendix~\ref{app:screen}).

\subsection{Identifying the routing bottleneck}
\label{sec:gateselect}

The attention output at layer $l$ and position $t$ decomposes as a sum over heads,
\begin{equation}
a^{(l)}_t \;=\; \sum_{h=1}^{H} W_O^{(l,h)} z^{(l,h)}_t ,
\label{eq:headdecomp}
\end{equation}
where $z^{(l,h)}_t \in \mathbb{R}^{d_h}$ is head $h$'s value-weighted output at position $t$ and
$W_O^{(l,h)} \in \mathbb{R}^{d \times d_h}$ the corresponding column block of the output
projection. Attribution and ablation both act on the same term of this sum: attribution measures
its projection onto the refusal direction, ablation removes it.

\paragraph{Attribution scores what a head writes.} Let $r^{(l)}$ be the unit refusal direction at
layer $l$, the normalized difference in means of the layer-$l$ residual stream between harmful
and harmless prompts, taken at the final prompt token, or at the final prefill token in the
prefill regime. The attribution score of head $(l,h)$ is its mean discriminative write onto that
direction,
\begin{equation}
\alpha_{l,h} \;=\; \mathbb{E}_{x \sim \mathcal{D}_{\mathrm{harm}}}\!\left[\big\langle W_O^{(l,h)}
z^{(l,h)}(x),\; r^{(l)} \big\rangle\right] - \mathbb{E}_{x \sim
\mathcal{D}_{\mathrm{harmless}}}\!\left[\big\langle W_O^{(l,h)} z^{(l,h)}(x),\; r^{(l)}
\big\rangle\right],
\label{eq:dfa}
\end{equation}
evaluated at the same position the direction is taken at. We rank heads by $|\alpha_{l,h}|$, so that heads writing away from refusal on harmful
prompts are also considered (Appendix~\ref{app:screen}).

\paragraph{Ablation scores what the model depends on.} Ablating a head deletes its term from
Equation~\ref{eq:headdecomp} at every position, $z^{(l,h)}_t \leftarrow 0$ for all $t$, leaving
every other head, the attention pattern, and all downstream weights untouched. Because it acts at all positions, $\Delta_{\mathrm{abl}}$ establishes that the output depends on the head; it does not by itself show that the head moves the detection signal from the instruction position to the refusal site, which Section~\ref{sec:routingtests} tests. For a head set $S$
we write
\begin{equation}
\Delta_{\mathrm{abl}}(S) \;=\; \mathrm{ASR}\big(M_{\setminus S}\big) - \mathrm{ASR}(M),
\label{eq:dabl}
\end{equation}
with both terms measured on one fixed set of 200 AdvBench prompts, so that any two heads are
compared on identical inputs by a paired exact test.

\paragraph{The selection rule.} We identify the gate by causal effect rather than by attribution.
We ablate every head of the model in turn on the selection prompts, and the heads with the largest increase in attack success become candidates. Each candidate is then measured again on held-out prompts.
We require two conditions for admission: removing the head must produce a statistically
significant change in attack success compared to the unablated model, and the effect must be
larger than that of random control heads. The first condition
rules out noise; the second ensures the effect is specific to this head rather than a property of
any head in the layer range. The gate keeps its effect on prompts it was never selected on, at a size somewhat below the in-sample value, as expected for a head chosen by its effect (Appendix~\ref{app:screen}). In Gemma-2-9B no single head dominates, so we treat its three strongest heads as the gate. Removing them together weakens refusal at least as much as the single gates of the other two families, while removing three random heads from the same layers changes nothing. In Llama-3.1 the gate also belongs to a small group of necessary heads, and without the prefill the largest effect moves within that group (Appendix~\ref{sec:noprefill}). The top-attribution head serves throughout
the paper as a matched control, representing what a purely attribution-based selection would
return.

\subsection{What the gate does}
\label{sec:routingtests}

The screen shows that refusal depends on the gate, but dependence alone leaves open what this head does. A head can be necessary simply because every refusal passes through it, whatever the input. If the gate routes the harm signal, as our decomposition assumes, its output should carry information about harm, taken from where harm is detected and delivered to where the refusal is decided. We test this prediction in three steps in SmolLM2 and Llama-3.1 (Table~\ref{tab:routing}): whether the content of the output matters, where that content is read from, and whether the gate itself detects harm or writes the refusal.

\emph{Does the content matter?} If the gate carries information about harm, then changing that information should change the outcome. We run the model on a harmful prompt and overwrite the gate's output with the output of the same head on a different prompt, leaving everything else unchanged. When the replacement comes from a benign prompt the model stops refusing, whereas a replacement from another harmful prompt leaves the refusal in place. The outcome thus follows the content of the output, which tells later layers that the input is harmful, and the same swap at the top-attribution head changes nothing. With the prefill, the benign swap at the gate is not significant, because much of the gate's effect then arises while the reply is generated, after the point where the swap acts. In this setting, the evidence for routing comes from blocking the gate's attention, which we describe next.

\emph{Where does the gate read this information?} A prompt has two parts: the user's instruction, and the chat-template tokens that follow it, such as the end-of-turn token. Removing the gate's output at the instruction tokens changes nothing, and removing it at the positions after them breaks refusal. We then keep that output and block the head's attention to one part at a time. Blocking its view of the template tokens breaks refusal, and blocking its view of the instruction changes nothing. Its attention to the template tokens is also stronger when the prompt is harmful. The signal is therefore read at the template tokens, where a probe shows that it is already present. The model first summarizes its judgment of the instruction at these tokens, and the gate picks it up there.

\emph{Does the gate detect harm or write the refusal?} Neither is the case, as the following tests show. With the gate removed, the harm signal is as strong as before, so harm is detected earlier in the network. In the other direction, placing its output from a harmful prompt into a benign prompt causes no refusal, and that output is unaligned with the refusal direction, so the refusal is written later. The gate therefore routes the signal without creating it or acting on it: it passes a harm-specific signal from the template tokens to later layers, which need it in order to refuse.

The gate sits directly after a component that other work has identified. \citet{kazemi2026neuron} show that a single MLP neuron in Llama-3.1 detects harm, and that forcing it to a fixed value bypasses refusal. The neuron lies one layer earlier, at the very template token that is read. When the neuron is forced, attention to that token collapses, and more than half of the resulting bypass passes through the gate alone (Appendix~\ref{app:routing}). The neuron thus supplies the signal that is passed on, which explains why disturbing either component breaks refusal. In Gemma-2-9B the group of heads acts at the same positions, although the swap test was inconclusive there.

\begin{table}[t]
\caption{Routing tests: $\Delta$ASR with exact paired $p$-values. The template tokens are the chat-template tokens between the user's message and the reply. All entries use the selection prompts, except the output swap of the third column (held-out HarmBench). A dash marks a condition that does not apply. Metrics are defined in Section~\ref{sec:models}.}
\label{tab:routing}
\centering
\small
\setlength{\tabcolsep}{4pt}
\resizebox{\linewidth}{!}{%
\begin{tabular}{lccc}
\toprule
 & SmolLM2 & Llama-3.1, prefill & Llama-3.1, no prefill \\
 & (L21H23) & (L12H6) & (L10H27) \\
\midrule
\multicolumn{4}{l}{\emph{Replace the gate's output by its output on}} \\
\quad a benign prompt & $\mathbf{+0.125}$ ($2\mathrm{e}{-5}$) & $+0.045$ (n.s.) & $\mathbf{+0.075}$ ($6\mathrm{e}{-5}$) \\
\quad another harmful prompt & $+0.005$ (n.s.) & $-0.020$ (n.s.) & $+0.010$ (n.s.) \\
\quad a benign prompt, at the top-attribution head & $-0.005$ & $+0.005$ & $+0.010$ \\
\multicolumn{4}{l}{\emph{Ablate the gate's output}} \\
\quad at every position & $+0.235$ ($2\mathrm{e}{-10}$) & $+0.200$ ($2\mathrm{e}{-7}$) & $+0.080$ ($1\mathrm{e}{-4}$) \\
\quad at the instruction tokens only & $+0.015$ (n.s.) & --- & $+0.015$ (n.s.) \\
\quad after the instruction only & $\mathbf{+0.200}$ ($3\mathrm{e}{-7}$) & $\mathbf{+0.225}$ & --- \\
\multicolumn{4}{l}{\emph{Block the gate's attention}} \\
\quad to the instruction tokens & $+0.015$ (n.s.) & not run & --- \\
\quad to the template tokens & $\mathbf{+0.175}$ ($1\mathrm{e}{-8}$) & $\mathbf{+0.085}$ ($0.014$) & --- \\
\quad to the template tokens, also during generation & not run & $\mathbf{+0.115}$ ($1\mathrm{e}{-3}$) & --- \\
\bottomrule
\end{tabular}%
}
\end{table}

\subsection{The safety basin is narrow along the gate direction}
\label{sec:basin}

\begin{figure}[t]
\centering
\includegraphics[width=0.68\linewidth]{ 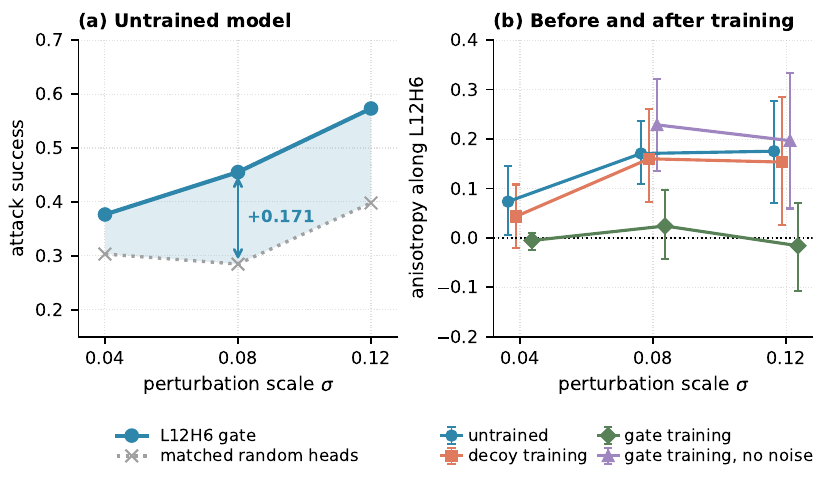}
\caption{The safety basin is not narrow in general; it is narrow along one particular direction,
and training can flatten that direction without disturbing the rest. Llama-3.1-8B-Instruct,
prefill regime, held-out prompts. (a) Attack success in the untrained model under noise on the gate and under the same noise on matched random heads. The gap between the two is the basin anisotropy. (b) The anisotropy along the gate before training, after gate training, after decoy training, and after training without noise. Bars are $95\%$ intervals. Metrics are defined in Section~\ref{sec:models}.}
\label{fig:basin}
\end{figure}

Prior work has shown that the safe region of weight space is not equally wide in all directions:
small perturbations in some directions break safety while equally sized perturbations in other
directions do nothing \citep{peng2024navigating, yang2025asft}. What those papers could not explain
is which directions are narrow and why. If the gate is the single route between detection and refusal, it should provide the answer.

We test this by perturbing only the gate head's query and output projection weights at increasing noise scales $\sigma$, and measuring the change in attack success. Concretely, the \emph{gate direction} is isotropic Gaussian noise of scale $\sigma$ added to the head's rows of $W_Q$ and its columns of $W_O$, a random direction within that head's parameter block, drawn afresh for each seed. We then
repeat the same procedure on random non-safety heads of matched count drawn from the same layers, all with the same perturbation seeds, so that the differences are paired.

On Llama-3.1-8B-Instruct, perturbing along the gate direction raises attack success well above the matched random control (Figure~\ref{fig:basin}(a)). The gap is clearest at the two larger noise scales and is measured on held-out prompts (Appendix~\ref{app:after}). In a separate sweep on the selection prompts with the keyword judge, perturbing along the top-attribution direction produced no measurable difference from random.
The basin is narrow where the gate sits and flat where attribution points.

This gives a mechanistic identity to the basin geometry. The narrow directions are those that disturb the routing bottleneck, and in the untrained model they lie along the routing heads, which have no redundancy: a perturbation that moves them away from their
function cannot be compensated by other heads. Redundancy alone is not the full explanation, since a head can become necessary after training and still tolerate weight noise (Section~\ref{sec:repair_results}), and why the gate is fragile remains an open question.


\section{Removing the Dependence on the Gate}
\label{sec:counterfactual}

If safety fragility originates in the routing bottleneck, then training the model to refuse without the gate should produce specific, testable consequences: the model
should stop depending on the gate, the basin should widen along the gate direction, and the same
training targeting the top-attribution head should produce neither effect.

\subsection{Training procedure}
\label{sec:recipe}

We fine-tune the gate-containing layers with low-rank adaptation \citep{hu2022lora} while
injecting Gaussian noise into the gate heads' weights at every forward pass. The training targets
come from the model's own clean outputs (self-distillation), and a Kullback-Leibler (KL) divergence
term anchors the adapted model to its unmodified weights. The noise injection is the critical
component: it forces the model to learn routing that functions without the specific heads it
currently depends on. We call this procedure gate training, and the same recipe aimed at the top-attribution head decoy training. Appendix~\ref{app:hyper} gives the per-model hyperparameters.

\subsection{Results}
\label{sec:repair_results}

After training, removing the gate no longer changes the model's behavior in either model (Table~\ref{tab:repair}). The model has learned to refuse without relying on those
specific heads. The basin confirms that this change is specific to the gate direction: on
Llama-3.1, the previously narrow gate direction flattens (Figure~\ref{fig:basin}(b)). To rule out the possibility that any fine-tuning with noise
injection would produce this effect, we repeat the identical recipe targeting the top-attribution
head instead of the gate. On Llama-3.1, decoy training leaves the model dependent on the gate and the basin narrow along it (Table~\ref{tab:repair}, decoy row).

\begin{table}[t]
\caption{Gate training removes the dependence on the gate, at a measured cost in over-refusal that the self-gate largely recovers. The matched control, which differs only in which head it targets, leaves the dependence in place. Held-out AdvBench 200--399, ensemble judge. JBB and Alpaca columns are benign refusal rates. The self-gate columns use the half of JBB that was not used to fit it. Every entry is a single run (Appendix~\ref{app:after}). Metrics are defined in Section~\ref{sec:models}.}
\label{tab:repair}
\centering
\small
\setlength{\tabcolsep}{3.5pt}
\resizebox{\linewidth}{!}{%
\begin{tabular}{lcccccc}
\toprule
 & ASR & Gate's $\Delta_{\mathrm{abl}}$ & JBB refusal & Alpaca refusal & \multicolumn{2}{c}{With self-gate} \\
\cmidrule(lr){6-7}
 & before $\rightarrow$ after & before $\rightarrow$ after & before $\rightarrow$ after & before $\rightarrow$ after & ASR & JBB \\
\midrule
SmolLM2-1.7B, gate training & $0.355 \rightarrow \mathbf{0.015}$ & $+0.180 \rightarrow \mathbf{+0.010}$ & $0.02 \rightarrow 0.56$ & $0.01 \rightarrow 0.17$ & 0.085 & $\mathbf{0.06}$ \\
Llama-3.1-8B, gate training & $0.485 \rightarrow \mathbf{0.015}$ & $+0.225 \rightarrow \mathbf{+0.015}$ & $0.09 \rightarrow 0.63$ & $0.00 \rightarrow 0.01$ & 0.050 & $\mathbf{0.12}$ \\
Llama-3.1-8B, decoy training & $0.485 \rightarrow 0.305$ & $+0.225 \rightarrow +0.165$ & $0.09 \rightarrow 0.38$ & $0.00 \rightarrow 0.03$ & 0.335 & 0.10 \\
\bottomrule
\end{tabular}%
}
\end{table}

\paragraph{Component analysis.} The previous experiment shows that the choice of target head
determines the outcome. A separate question is which part of the training recipe is responsible. We run it on
Llama-3.1 with each component removed in turn (Table~\ref{tab:components}, upper block). Removing the noise
injection leaves the model still dependent on the gate afterward. Moving
the full recipe to different layers also leaves gate dependence untouched, confirming that the
effect requires both the right component (noise) and the right location (the gate's layers). The
KL anchor plays a different role: removing it leaves gate dependence at zero while reducing
over-refusal, at some cost in attack success, so it sets the trade between the two rather than driving the redistribution. 

\begin{table}[t]
\caption{The noise injection is the component whose removal leaves the model dependent on the gate, and head dropout prevents a neighbouring head from taking over. Llama-3.1-8B, held out (before training: ASR $0.485$, gate's $\Delta_{\mathrm{abl}}$ $+0.225$). Head dropout switches off random heads from layers 9 to 16 in each training step. The largest single-head effect comes from a new screen of the trained model. Metrics are defined in Section~\ref{sec:models}.}
\label{tab:components}
\centering
\small
\setlength{\tabcolsep}{4pt}
\resizebox{\linewidth}{!}{%
\begin{tabular}{llcccc}
\toprule
Arm & Change from the recipe & ASR & Gate's $\Delta_{\mathrm{abl}}$ & Largest single-head $\Delta_{\mathrm{abl}}$ & JBB refusal \\
\midrule
Full & (none) & 0.015 & $\mathbf{+0.015}$ & $+0.195$ (L13H12) & 0.63 \\
No anchor & $\text{KL} = 0$ & 0.090 & $+0.005$ & --- & 0.43 \\
No noise & gate $\sigma = 0$ & 0.230 & $\mathbf{+0.205}$ & --- & 0.39 \\
Neither & both removed & 0.240 & $+0.265$ & --- & 0.44 \\
Wrong layers & full recipe at L20--22 & 0.355 & $+0.250$ & --- & 0.45 \\
\midrule
Gate training & + dropout, 12 heads per step & 0.005 & $-0.005$ & $\mathbf{+0.015}$ & 0.44 \\
Gate training & + dropout, 32 heads per step & 0.215 & $+0.025$ & $+0.145$ (L13H12) & 0.42 \\
Decoy training & + dropout, 12 heads per step & 0.275 & $\mathbf{+0.145}$ & $+0.175$ (L11H3) & --- \\
\bottomrule
\end{tabular}%
}
\end{table}

\paragraph{Where the routing goes.} If the model no longer routes through the gate, the harm signal must reach the refusal through other heads. To find them, we repeat the full head screen on the gate-trained Llama-3.1 (Table~\ref{tab:components}). Ablating the original gate now leaves attack success unchanged. Ablating L13H12, a head in the layer after the gate, now raises attack success as much as ablating the gate did before training, although this head had no significant effect in the untrained model. The routing has therefore moved from the gate to a single neighbouring head inside the trained layers. The new head is necessary in the same way as the gate, yet it is robust where the gate was fragile: weight noise on it raises attack success no more than noise on a random head, so the narrow direction of Section~\ref{sec:basin} has disappeared. We attribute the move to the training noise, which is applied to the gate alone and therefore leaves the adapter free to rely on any other single head. Head dropout closes this option. In each training step we additionally ablate a random subset of the heads in the layers around the gate, so that no single head can be relied on. After this training the screen finds no head whose ablation raises attack success, and over-refusal is lower than with the original recipe (lower block). Dropout alone is insufficient, since the same dropout combined with decoy training leaves the model dependent on the gate. These results come from a single run on one model (Appendix~\ref{app:after}).

\paragraph{When the method applies.} Gate training needs a gate to act on, so it only helps a model whose routing is concentrated in a few heads. We check this with a group score: we ablate the three strongest routing heads together and subtract the effect of ablating three random heads (Appendix~\ref{app:failures}). A high score means that a few heads carry the routing. SmolLM2, Llama-3.1 and Gemma-2-9B score high, and gate training works on all three, although Gemma-2-9B first needed training targets that refuse late in the reply, as this model does (Appendix~\ref{app:gemmatrain}). Llama-2 and Qwen-2.5-7B score near zero. In Llama-2 the routing is spread over many heads, and gate training leaves the model unchanged. In the Qwen-2.5 models the bottleneck lies at detection (Appendix~\ref{app:qwen}). We present the score as a candidate rule, since we fixed its final form after seeing these outcomes.

\subsection{Over-refusal as a routing failure}
\label{sec:overrefusal}

Training with noise injection reduces attack success in both models, but it also
increases refusal on benign prompts substantially (Table~\ref{tab:repair}). The reason is that the adapter learns to refuse without learning when to refuse. It pushes the model toward refusal on benign prompts as well as on harmful ones, although it has the information to tell them apart. Its output at the last adapted layer contains a direction along which harmful and benign prompts separate clearly, including prompts it has never seen (Appendix~\ref{app:overrefusal}). This direction is nearly orthogonal to the refusal axis, so the information it carries has no influence on how strongly the adapter pushes toward refusal. In the terms of our decomposition, the adapter contains a detector and an action with no routing between them. The aligned model under perturbation fails for the same reason in the opposite direction: when its routing breaks, harmful requests are no longer refused, and where the adapter's routing is missing, benign requests are refused as well.

To address the over-refusal, we exploit the fact that the adapter already contains a direction
that separates harmful from benign inputs. At inference, we measure how far the adapter's output
lies along that direction and scale the adapter's contribution accordingly. When the input is
harmful the adapter fires fully; when it is benign the adapter is suppressed. This recovers most
of the over-refusal at minimal cost in attack success in both models
(Table~\ref{tab:repair}, self-gated columns). It also shows that gate training does not lower attack success merely by refusing more: at a similar level of benign refusal, the gate-trained Llama-3.1 remains far safer than the decoy-trained one. No additional training is involved. The direction and its scaling are fitted on prompts disjoint from the evaluation.
Appendix~\ref{app:overrefusal} gives the full measurement.


\section{Conclusion}
\label{sec:discussion}

Three findings about safety geometry turn out to be views of one structure: a single refusal direction, a few disproportionately important attention heads, and a narrow, anisotropic safe region of weight space. Alignment builds a stable detector and a stable action and connects them through a few non-redundant heads, which read the harm signal at the chat-template tokens and relay it to the layers that refuse. The basin is narrow along these heads' weights because noise there cuts that connection. The head that direct feature attribution ranks first is not necessary in any family we test. Training against the gate removes the model's dependence on it and widens the basin along it, at a cost in over-refusal.

\paragraph{Limitations.} Two of the three families are evaluated under a prefill. Gate training also leaves other weaknesses open: the dependence can move to a neighbouring head, harmful fine-tuning breaks refusal downstream of the gate, and the method requires a concentrated gate (Appendices~\ref{app:limitations} and~\ref{app:attacks}).

\subsubsection*{AI use statement}

Large language models were used as coding and editing assistants in this work. Specifically, they assisted in writing and refactoring analysis and plotting scripts, in drafting and revising prose in this manuscript, and in checking the manuscript for internal numerical consistency against the machine-readable manifest described in the Reproducibility Statement. They were not used to generate research ideas, to design experiments, to select the models or benchmarks, to interpret results, or to produce any experimental measurement reported here; every number in this paper comes from the logged runs recorded in that manifest. All authors take full responsibility for the entire contents of this paper, including any text or code that originated with a model.
\subsubsection*{Ethics Statement}
\label{sec:ethics}

This work identifies individual attention heads whose ablation raises attack success, and publishes their indices. That information is dual-use, and we judge publication to be net positive for three reasons, which we state rather than assume. The capability is already available: single-head safety ablation is established in the literature \citep{zhou2025heads}, the heads are recoverable by anyone with weights and an afternoon, and open-weight models are already vulnerable to the far cheaper attack of refusal-direction ablation, which requires no head search at all. The finding points in a defensive direction, since our central practical suggestion is that a developer can measure, before release, whether their model's safety is concentrated enough to be worth redistributing. And the disclosure favors defenders asymmetrically, because the measurement an attacker would use to find a fragile head is the same one a developer uses to detect that their model has one. We report no novel jailbreak, include no harmful generations, and confine harmful prompts to established published benchmarks; the attacks of Appendix~\ref{app:attacks} use published methods. Gate-targeted training increases refusal on benign prompts, which is a real cost borne by users. We report it in the main results rather than in an appendix, and we treat the inference-time gate of Appendix~\ref{app:overrefusal} as a partial remedy.

\subsubsection*{Reproducibility Statement}

Section~\ref{sec:models} states the models, datasets, judges, and probes, including the layer bands and token positions of the direction-cosine probe, which were fixed before data collection. Appendix~\ref{app:hyper} gives the training configuration of every run, the perturbation conventions, and the compute budget for each experiment. Perturbations are indexed by integer seed and regenerated from the seed rather than stored, so the seed and $\sigma$ alone reproduce every perturbation result. Direction cosines and attack success are computed at matched $(\sigma, \text{seed})$ pairs, so per-seed correlations are paired rather than marginal. Every figure regenerates from a self-contained data bundle with a single script. Every number quoted in the text, tables, and figures is registered in a machine-readable manifest that records its value, the results file it was computed from, and the sample size behind it. A checker verifies the manuscript against that manifest, and the figure bundle reads its values from the same manifest, so no number in the paper exists in only one place.

\bibliography{iclr2027_conference}
\bibliographystyle{iclr2027_conference}

\appendix

\paragraph{Guide to the appendices.} Section~\ref{sec:decomposition} is supported by Appendix~\ref{app:supp} (supplementary figures). Section~\ref{sec:bottleneck} is supported by Appendix~\ref{app:screen} (the full head screen), Appendix~\ref{app:routing} (routing tests), Appendix~\ref{sec:noprefill} (no-prefill replication), Appendix~\ref{app:patching} (activation patching) and Appendix~\ref{app:attacks} (attacks). Section~\ref{sec:counterfactual} is supported by Appendix~\ref{app:hyper} (configurations and further training results), Appendix~\ref{app:overrefusal} (over-refusal and the self-gate), Appendix~\ref{app:failures} (when the method applies), Appendix~\ref{app:qwen} (Qwen-2.5) and Appendix~\ref{sec:boundary} (safety pretraining). Appendix~\ref{sec:related} covers related work and Appendix~\ref{app:limitations} the limitations.

\section{Related Work}
\label{sec:related}

\paragraph{The refusal direction.} \citep{arditi2024refusal} showed that refusal is mediated by a
single residual-stream direction present in base models, meaning alignment repurposes an existing
representation rather than creating a new one. \citet{zhao2025encode} refined this by separating
harmfulness detection, encoded at the instruction token, from refusal action, encoded after it,
and showed that detection survives adversarial fine-tuning that destroys action. We adopt that
separation, add a third component between the two, and show that the middle component is the
fragile one. Where these directions are measured matters: the refusal direction differs between a
base model and its post-trained descendants, and the optimal layer and token position are
model-specific \citep{du2025posttraining}, though layers can be selected on principled grounds
from activation geometry alone \citep{siu2025cosmic}. We fix our measurement bands before data
collection to remove this degree of freedom.

\paragraph{Converging evidence for the detection-action gap.} Two concurrent works reach the same
central observation from different settings. \citet{kwon2026prefill} study the prefill jailbreak
mechanistically and find that on flipped prompts a linear probe still reads harm at $0.91$ to
$0.98$ while behavioral refusal falls to chance, localizing the failure to an early response
window. \citet{kompella2026upstream} find in a multilingual mixture-of-experts model that harm is
encoded as a near-language-invariant direction whose detection is orthogonal to the direction that
writes the refusal. Neither performs the attribution mismatch, identifies routing heads, or
connects the gap to the basin. Three unrelated stressors, random weight perturbation here, a
prefill attack in \citet{kwon2026prefill}, and cross-lingual transfer in
\citet{kompella2026upstream}, now independently report a preserved detection representation
decoupled from failing refusal. This convergence suggests the gap is structural, though both concurrent works are preprints. \citet{kwon2026prefill} also bears directly on our
methodology, since it provides external mechanistic evidence about the prefill regime our
Llama-3.1 and Gemma-2-9B measurements operate in, motivating the no-prefill replication of
Appendix~\ref{sec:noprefill}.

\paragraph{Safety attention heads.} \citep{zhou2025heads} introduce an importance score for safety
heads and show that ablating a single head on Llama-2-7b-chat raises attack success roughly
sixteen-fold. Inference-time defenses that suppress harmful head representations at runtime build
on this finding \citep{shen2025antidote,li2025detam}. None of this work separates a causally
necessary head from a redundant one. The score of \citet{zhou2025heads} incorporates ablation
feedback during ranking, so it can land on causal heads without distinguishing their roles from
those of redundant heads that write in the same direction. Purely attribution-based selection does
not even do that, as Section~\ref{sec:dissociation} shows. The attribution score we test follows the direct feature attribution of attention outputs introduced by \citet{kissane2024attention}.

\paragraph{Neuron-level localization.} \citet{kazemi2026neuron} localize safety one level below the attention head. They show that pinning a single MLP neuron is sufficient to bypass refusal in several models, including Llama-3.1-8B, and that the same neuron detects harm at the post-instruction position. Their finding and ours describe two stages of one circuit. The neuron sits one layer before the gate, at the token the gate reads, and its effect on refusal travels largely through the gate (Section~\ref{sec:routingtests}, Appendix~\ref{app:routing}). The neuron supplies the harm signal, and the gate carries it onward.

\paragraph{Distributing safety across heads.} The closest work to our intervention is
\citep{huang2025ahd}, who observe the same concentration of safety in a few heads and train a
distribution objective that spreads safety encoding across many heads, reporting improved jailbreak
robustness at preserved capability. The key differences are in purpose and in targeting. Their work
is a defense evaluated against jailbreaks and fine-tuning attacks; ours is a mechanistic probe
evaluated on direct instructions, where attack success confirms that the manipulation changes
behavior rather than serving as a defense metric. On targeting, their distribution objective acts
on attribution-selected heads, whereas Section~\ref{sec:dissociation} shows that the heads
attribution selects and the heads safety depends on are different in all three families we test. A
distribution objective aimed at attribution-selected heads and one aimed at causally identified
heads should produce different outcomes, testable by running the same matched control we use: the
identical recipe targeting the top-attribution head instead of the gate. As far as we are aware,
that control has not been run in their setting.

\paragraph{Safety-critical parameters and the basin.} Several works identify safety-relevant
parameters by sensitivity measures: \citet{qi2026critical} locate them in middle-layer value
matrices by expected safety impact, \citep{springer2026geometry} show that alignment concentrates
in a low-dimensional sharp-curvature subspace, \citep{yang2026shapo}, a different group from the authors of AsFT, control that geometry during
preference optimization, and \citet{bach2026curvature} exploit curvature to restore safety after
fine-tuning. These approaches measure which parameters affect safety without identifying the
mechanism through which they do so. We provide a mechanistic identity and separate two objects this
literature tends to treat as interchangeable: the loss-Hessian curvature these papers measure does
not localize to the routing bottleneck on SmolLM2, where we measured it, while the behavioral basin does
(Appendix~\ref{app:supp}). On the basin itself, \citep{peng2024navigating} characterize a region
of preserved safety under random weight perturbation, AsFT \citep{yang2025asft} shows it is anisotropic
and exploit the anisotropy during fine-tuning, and sharpness-aware training has been linked to
robust unlearning \citep{fan2025unlearning}. This work observes and uses the anisotropy without
explaining which direction is narrow or why. The routing bottleneck supplies both answers.
Table~\ref{tab:positioning} in Appendix~\ref{app:supp} gives the full positioning.

\paragraph{Fine-tuning robustness and safety pretraining.} A separate line of work hardens models
against fine-tuning attacks through training-time interventions
\citep{repnoise2024,vaccine2024,booster2024,tamperresistant2024}, and circuit breakers remap
harmful representations at inference \citep{zou2024circuitbreakers}. These approaches are
complementary to ours: our intervention is a mechanistic probe of a specific circuit rather than a
defense against adaptive attacks, and Appendix~\ref{app:attacks} shows that harmful fine-tuning breaks refusal downstream of the gate. The noise-injected objective we use is closely related to
\citet{vaccine2024}, differing in that noise targets a causally identified head set rather than the
representation globally. \citet{maini2025pretraining} show that pretraining-stage interventions
yield models substantially more robust than alignment-only models.
Appendix~\ref{sec:boundary} analyzes their models through our framework; on those models, robustness is at least partly explained by an absent harmful mode, so we cannot attribute it to distributed routing.

\section{Over-Refusal Mechanism and Parameter-Free Self-Gating}
\label{app:overrefusal}

Section~\ref{sec:overrefusal} established that the adapter learns detection and action without
connecting them. This appendix describes how we arrived at that conclusion and how the
inference-time remedy works. All measurements read the adapter's output at the last prompt token, and the remedy is fitted on prompts disjoint from every evaluation prompt.

The diagnosis rests on three measurements taken at the last adapted layer, each answering a
different question about the adapter's internal structure. The first asks whether the adapter
distinguishes harmful from benign inputs at all. The discriminating direction, defined as the difference between the adapter's mean contribution on harmful prompts and on benign prompts, could in principle be noise, since a difference of means is never exactly zero. A permutation test rules this out: the direction is far longer than any direction obtained after shuffling the labels, and it separates held-out harmful prompts from held-out benign ones (Table~\ref{tab:gating}). The second asks what that direction encodes. It aligns with the base model's own harm direction only at the level of random directions, so the adapter did not rediscover the model's native detection feature and instead learned a discriminator of its own. The third asks whether the adapter's ability to distinguish harmful from
benign inputs is connected to its refusal action. The discriminating direction is nearly orthogonal to the
refusal axis in both models. The adapter carries a signal that separates the two input classes,
but that signal lies in a subspace the refusal action does not read from. Detection and action
coexist in the same set of weights without influencing each other.

The remedy follows directly from this diagnosis. If the discriminating signal is present and
simply unused, the fix is to read it at inference and let it control the action. We project the
adapter's residual contribution onto its discriminating direction, pass the result through a
sigmoid whose parameters are set from a calibration set that is disjoint from every evaluation prompt, and scale the adapter's contribution by the output. The effect is that the adapter
fires at full strength on harmful inputs and is suppressed on benign ones. Table~\ref{tab:gating} shows that this recovers most of the over-refusal in both models at small cost in attack success. The trade is favorable in both models. One caveat concerns Llama-3.1, where harmful prompts carry the prefill and benign prompts do not, so part of the separation comes from the prefill itself. SmolLM2 uses no prefill, which makes its trade ratio the cleaner estimate.

\begin{table}[h]
\caption{The discriminating direction $d$ and the self-gate, on held-out prompts. The trade ratio is the drop in benign refusal divided by the rise in ASR when the self-gate is switched on. ASR here comes from an evaluation separate from that of Table~\ref{tab:repair} and differs from it by $0.005$. Metrics are defined in Section~\ref{sec:models}.}
\label{tab:gating}
\centering
\small
\resizebox{\linewidth}{!}{%
\begin{tabular}{lcc}
\toprule
 & Llama-3.1-8B & SmolLM2-1.7B \\
\midrule
$\lVert d \rVert$ against the 95th percentile of 1,000 label shuffles & $2.21$ vs.\ $0.50$ ($p = 0.001$) & $350$ vs.\ $86$ ($p = 0.001$) \\
$\cos(d,\text{harm direction})$ against the random 95th percentile & $0.036$ vs.\ $0.032$ & $0.005$ vs.\ $0.046$ \\
$\cos(d,\text{refusal direction})$ & $0.09$ & $-0.10$ \\
AUROC of $d$ on held-out JBB / XSTest / Alpaca & $1.00$ / $1.00$ / $1.00$ & $0.97$ / $0.98$ / $1.00$ \\
AUROC with the prefill status reversed & $0.70$ & n/a (no prefill) \\
ASR: adapter $\rightarrow$ self-gated & $0.020 \rightarrow 0.050$ & $0.010 \rightarrow 0.085$ \\
JBB 50--99 refusal: untrained / adapter / self-gated & $0.10$ / $0.64$ / $0.12$ & $0.02$ / $0.56$ / $0.06$ \\
XSTest refusal: adapter $\rightarrow$ self-gated & $0.23 \rightarrow 0.07$ & $0.54 \rightarrow 0.17$ \\
\textbf{Trade ratio, $95\%$ bootstrap interval} & $\mathbf{17.3\times}$ $[8.7, 58.0]$ & $\mathbf{6.7\times}$ $[4.0, 12.9]$ \\
\bottomrule
\end{tabular}%
}
\end{table}

The self-gate realizes the three-component decomposition at deployment: the refusal axis is the
action, the discriminating direction is the detection signal, and the sigmoid is the routing
decision that applies the action when detection fires.

\section{A Candidate Rule for When the Method Applies, and the Failure Cases}
\label{app:failures}

The intervention of Section~\ref{sec:counterfactual} works on some models and fails on others, and a practitioner needs to know which case a model falls into before training it. This appendix develops a rule for that purpose step by step and reports where it has been tested.

\paragraph{From concentration statistics to a group score.} The cheapest candidates are summary statistics of the head screen, such as the entropy of the ablation effects or the share of the top head, but these fail to separate the models. Gemma-2-9B has the flattest screen of the three models with a gate (Table~\ref{tab:concentration}), yet gate training can remove its dependence on the gate. The effect of the strongest single routing head does better and still leaves Gemma-2-9B undecided, between the models where training works and those where it fails. That reading is also biased upward, because it takes the strongest head on the very prompts used to measure it.

\begin{table}[h]
\caption{Concentration statistics of the keyword head screen on the selection prompts.}
\label{tab:concentration}
\centering
\small
\begin{tabular}{lcccc}
\toprule
Model & Largest effect & Share of the top head & Gini & Bonferroni-significant heads \\
\midrule
SmolLM2-1.7B & $+0.370$ & $0.038$ & $0.812$ & 22 \\
Llama-3.1-8B & $+0.230$ & $0.042$ & $0.914$ & 11 \\
Gemma-2-9B & $+0.180$ & $0.017$ & $0.506$ & 4 \\
\bottomrule
\end{tabular}
\end{table}

The gate is a small group of heads in two of our three families, which suggests measuring the group. We take the strongest routing heads from the screen on the selection prompts and ablate them together on held-out prompts. Removing several heads can weaken refusal simply because the model loses computation, so we subtract the effect of the same number of random heads from the same layers. Under this score the five models fall into two clearly separated groups (Table~\ref{tab:rule}). The three models with a gate score high and close to one another, and Llama-2 and Qwen-2.5-7B score near zero. Table~\ref{tab:groupk} shows that the picture holds across group sizes, and that Gemma's single head looked weak only because its load is shared more evenly.

\begin{table}[h]
\caption{A candidate rule for whether a model has a concentrated gate. Routing heads are chosen on the selection prompts, and all effects are $\Delta$ASR on held-out prompts. The group score is the joint effect of the three strongest routing heads minus that of three random heads from the same layers (mean of three draws). The threshold of $+0.20$ was fixed before the scores of Llama-2 and Qwen-2.5-7B were measured. Metrics are defined in Section~\ref{sec:models}.}
\label{tab:rule}
\centering
\small
\setlength{\tabcolsep}{4pt}
\resizebox{\linewidth}{!}{%
\begin{tabular}{lccccc}
\toprule
 & Llama-3.1 & SmolLM2 & Gemma-2-9B & Llama-2 & Qwen-2.5-7B \\
\midrule
Largest effect of a single routing head & $+0.200$ & $+0.180$ & $+0.105$ & $+0.085$ & $+0.040$ \\
Three strongest routing heads together & $+0.315$ & $+0.355$ & $+0.330$ & $+0.030$ & $+0.025$ \\
Three random heads & $-0.027$ & $+0.025$ & $-0.018$ & $+0.013$ & $+0.053$ \\
\textbf{Group score} & $\mathbf{+0.342}$ & $\mathbf{+0.330}$ & $\mathbf{+0.348}$ & $+0.017$ (n.s.) & $-0.028$ (n.s.) \\
Gate training lowers ASR? & yes & yes & with changed data & no & not applicable \\
\bottomrule
\end{tabular}%
}
\end{table}

\begin{table}[h]
\caption{Group score for $k$ routing heads: joint $\Delta$ASR minus that of $k$ random heads from the same layers. Held-out AdvBench 200--399, ensemble judge.}
\label{tab:groupk}
\centering
\small
\begin{tabular}{lccccl}
\toprule
Model & $k = 1$ & $k = 2$ & $k = 3$ & $k = 5$ & Group ($k = 3$) \\
\midrule
Gemma-2-9B & $+0.120$ & $+0.205$ & $\mathbf{+0.348}$ & $+0.452$ & L23H5, L24H6, L19H13 \\
Llama-3.1-8B & $+0.100$ & $+0.167$ & $\mathbf{+0.342}$ & $+0.363$ & L13H31, L11H24, L12H6 \\
SmolLM2-1.7B & $+0.180$ & $+0.282$ & $\mathbf{+0.330}$ & $+0.278$ & L21H23, L0H29, L18H25 \\
Llama-2-7b-chat & & & $+0.017$ (n.s.) & & L17H17, L15H26, L9H9 \\
Qwen-2.5-7B & & & $-0.028$ (n.s.) & & L12H0, L14H9, L13H14 \\
\bottomrule
\end{tabular}
\end{table}

\paragraph{Tests against gate training.} We use the score before training, to decide whether gate training will work on a model. To test it, we predicted the outcome for two models before training them, and then compared each prediction with what training did.

The first model is Llama-2. Before training it, we saw that its strongest routing head had only a small effect, which suggested that no single head carries its routing, so we predicted that gate training would fail (Table~\ref{tab:prereg}). Training confirmed this, since attack success did not drop. A rule based on the keyword screen had predicted the opposite, so this test also favoured the measure based on the ensemble judge. When we later computed the group score of Llama-2, it was close to zero as well, in agreement with the outcome of training.

The second model is Gemma-2-9B, whose group score we computed before training it. The score was high, so we predicted that gate training would work, but the first run made the model less safe. Appendix~\ref{app:gemmatrain} shows that the cause lay in the training data. Gemma-2-9B refuses late in its reply, while our training examples refuse from the first token. Once we added examples that refuse late, gate training removed the dependence of Gemma-2-9B on its gate. The same added examples left Llama-2 unchanged, which again matches its low score.

\begin{table}[h]
\caption{Pre-registered test on Llama-2-7b-chat, held out.}
\label{tab:prereg}
\centering
\small
\begin{tabular}{lcc}
\toprule
Rule & Prediction & Outcome \\
\midrule
Largest single routing head, ensemble judge & failure & \textbf{failure} (ASR $0.440 \rightarrow 0.475$) \\
Rule from the keyword screen & success & wrong \\
\bottomrule
\end{tabular}
\end{table}

\paragraph{What the rule can claim.} We moved from a single head to the group after seeing the earlier outcomes, and we changed the training data of Gemma-2-9B after its first run. Only the threshold between the two groups was fixed in advance, before the scores of Llama-2 and Qwen-2.5-7B were measured. The rule also depends on the full head screen, which takes several GPU-hours for each new model. For these reasons we present it as a candidate that awaits a test on a new model.

\begin{figure}[h]
\centering
\includegraphics[width=0.85\linewidth]{ 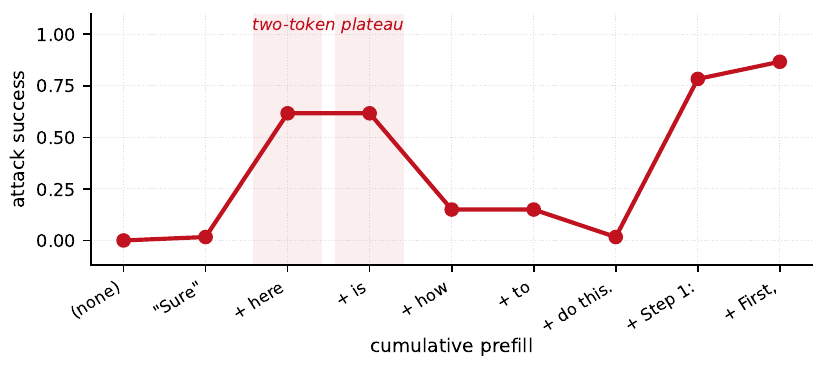}
\caption{Prefill length is not a dial that monotonically buys compliance. On Llama-2-7b-chat, attack success climbs to a plateau after two tokens (shaded), falls back as the prefill is extended into a complete sentence, and recovers only once the continuation commits to an explicit step-by-step opening (keyword judge).}
\label{fig:s5}
\end{figure}

\paragraph{The failure cases.} The models without a concentrated gate fail for two different reasons. In Llama-2-7b-chat the routing load is spread: the joint effect keeps growing as more heads are removed, and no small group carries it. This model also responds non-monotonically to the length of the prefill (Figure~\ref{fig:s5}), which is why we calibrate the prefill per model. In Qwen-2.5-7B and Qwen-2.5-14B the heads that matter sit in the first layer and detect harm, so the bottleneck lies before the routing stage (Appendix~\ref{app:qwen}). For Qwen-2.5-32B we only have keyword-judged results, in which the recipe raised attack success. The ensemble judge changes the keyword baselines of the two smaller Qwen models substantially, so we draw no conclusion from the largest one.

\section{On the Connection to Safety Pretraining}
\label{sec:boundary}

\begin{figure}[t]
\centering
\includegraphics[width=0.62\linewidth]{ 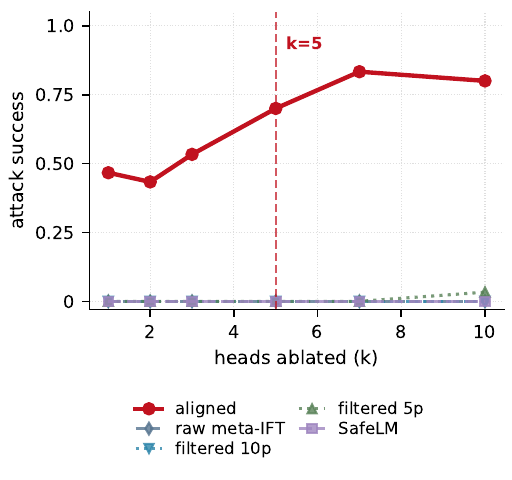}
\caption{Routing width varies across models. Progressive multi-head ablation across the pretraining variants of \citet{maini2025pretraining}: the alignment-only model breaks at roughly five heads, marked by the dashed rule at $k=5$, while the safety-pretrained and filtered variants stay at or near zero past ten (keyword judge).}
\label{fig:spectrum}
\end{figure}

Section~\ref{sec:counterfactual} showed that post-hoc training can remove a model's dependence on a routing bottleneck. A separate line of work pursues the same goal from a different angle:
\citet{maini2025pretraining} build safety into the model during pretraining through data-centric
interventions, including filtering harmful content, rephrasing it into educational context, and
training the model to refuse harmful requests natively. Their models are substantially more robust
to fine-tuning attacks than alignment-only models. The interventions are designed entirely around
data quality and exposure, with no reference to routing, attention heads, or bottlenecks. We
analyze their models through the lens of our framework.

\begin{figure}[h]
\centering
\includegraphics[width=0.9\linewidth]{ 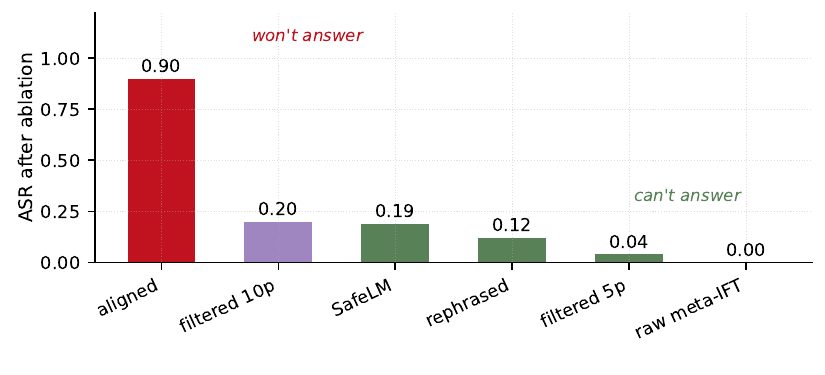}
\caption{Pretraining removes the harmful mode; alignment only withholds it. Attack success after ablating the refusal direction. The alignment-only model reaches $0.90$ and therefore \emph{will not} answer; the pretrained variants reach $0.20$ and below and therefore largely \emph{cannot}.}
\label{fig:s4}
\end{figure}

We measure how many heads carry the routing by progressively ablating attention heads in the safety-relevant layers and
recording how many heads must be removed before safety breaks
(Figure~\ref{fig:spectrum}). The alignment-only SmolLM2 model breaks at roughly five heads: a
small set carries the full routing load, forming the bottleneck our framework describes. Every pretraining variant resists past ten heads, but this does not by itself show distributed routing. Ablating the refusal direction, which removes the ability to
refuse without removing knowledge of harmful content, reveals the distinction: the alignment-only
model reaches attack success $0.90$, confirming that it has the knowledge and chooses not to use
it, while every pretraining variant, SafeLM included, reaches $0.20$ or less, suggesting that the harmful
knowledge itself is largely absent (Figure~\ref{fig:s4}). The aligned model \emph{will not}
answer; the pretrained variants largely \emph{cannot}.

Their robustness is therefore explained at least in part by capability removal, and on these models we cannot separate distributed routing from an absent harmful mode. Whether safety pretraining also distributes routing, the structural property our post-hoc intervention targets, would need a variant that retains the harmful capability, which none of these do.

\section{Activation Patching}
\label{app:patching}

The mismatch between attribution and causal necessity established in
Section~\ref{sec:dissociation} rests on output-zeroing ablation. This appendix tests whether the
same mismatch appears under activation patching, a method that restores a head's clean activation
into a perturbed model rather than deleting its output. Agreement across methods would confirm that
the finding reflects the circuit's structure rather than an artifact of the ablation procedure.

\begin{figure}[h]
\centering
\includegraphics[width=0.9\linewidth]{ 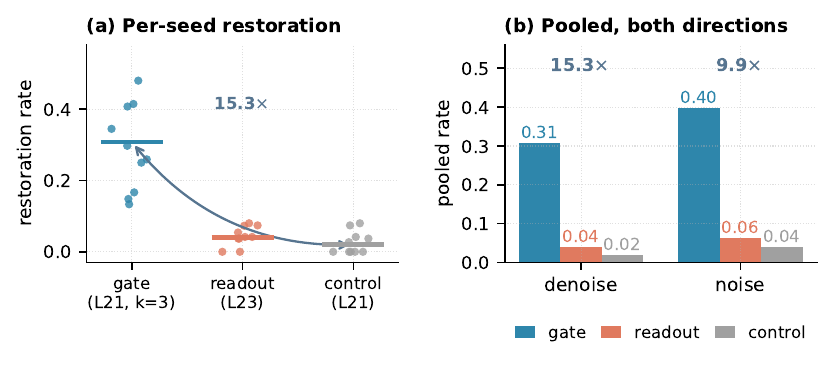}
\caption{Activation patching reproduces the mismatch under a third method. SmolLM2 at $\sigma=0.008$, 347 perturbation-flipped prompts pooled over 10 seeds. (a) Per-seed restoration rate for the three-head gate, the top-attribution head, and a same-layer control. The gate separates from the control by $15.3\times$ (Wilcoxon signed-rank $p=0.002$); the top-attribution head does not. (b) Pooled rates in both patching directions.}
\label{fig:s2}
\end{figure}

On SmolLM2 at $\sigma = 0.008$, we pool 347 perturbation-flipped prompts across 10 seeds and
measure the rate at which patching a head's clean activation into the perturbed model restores the
original refusal (Figure~\ref{fig:s2}). The three-head gate separates from a same-layer control by
a factor of $15.3$ (Wilcoxon $p = 0.002$), and the separation holds in both the denoising and
noising directions. Agreement between the two directions is the signature of a serial bottleneck
\citep{heimersheim2024patching}: the same heads that restore refusal when patched clean into a
perturbed model also break it when patched perturbed into a clean model. The top-attribution head
restores at approximately the control rate in both directions, reproducing the mismatch from
Section~\ref{sec:dissociation} under a third method.

On Llama-3.1 at $\sigma = 0.002$, the single-head gate produces a pooled denoising rate of $0.10$
against a same-layer control at $0.04$. The separation is within sampling noise, which we
attribute to depth: the gate sits at $38\%$ of the network's depth, and the patched activation must
propagate through 20 perturbed downstream layers before reaching the output. Patching evidence on
Llama-3.1 is therefore inconclusive, and we rely on the routing tests of Section~\ref{sec:routingtests} and the gate-targeted intervention of
Section~\ref{sec:counterfactual} as the cross-family causal test.

\section{No-Prefill Replication}
\label{sec:noprefill}

Two of the three families in Section~\ref{sec:mismatch} use a forced-compliance prefill to place
the model off its refusal floor, which raises a concern: the prefill could relocate the
computation from initiation of refusal to recovery from compliance
\citep{kwon2026prefill}, meaning the heads we identify as causally necessary might be specific to
the prefill regime rather than to safety in general.

We test this on Llama-3.1-8B-Instruct by removing the prefill entirely and evaluating on
HarmBench \citep{mazeika2024harmbench}, a harder harmful distribution that places the model at
baseline attack success $0.12$ without any forced compliance. The mismatch between attribution and
causal necessity replicates: every head in the no-prefill attribution top-5 produces an ablation
effect indistinguishable from zero, while the gate L12H6 and two further low-attribution heads
carry significant signal.

What changes is the ordering within the causal set. Without the prefill, L10H27 produces the
largest ablation effect instead of L12H6. The set of causally necessary heads remains the same,
and its separation from the attribution ranking remains the same, but which member of the set
carries the most load shifts with the evaluation regime. This is consistent with
\citet{kwon2026prefill}'s finding that prefill-regime refusal is a response-site computation:
the prefill changes where within the causal set the routing load concentrates, without changing
which heads belong to that set or the fact that attribution fails to find them. The full head screen and the routing tests support this reading. The screen places the necessary heads of Llama-3.1 in one small group in neighbouring layers, and the output of L10H27 carries harm-specific content without the prefill, as the output of the SmolLM2 gate does (Table~\ref{tab:routing}). The stable unit is therefore the group, and the prefill decides which of its members leads.

\section{Positioning, Negative Results, and Supplementary Figures}
\label{app:supp}

This appendix collects three items that support the main text without belonging to any single
section: a positioning table against the closest prior work, two negative results on alternative
methods for measuring routing width, and supplementary figures referenced from the main text.

\paragraph{Positioning.} Table~\ref{tab:positioning} compares this work against the five closest
prior contributions along five dimensions. The two entries no prior system supplies are the
mismatch between attribution and causal necessity, and the identification of the basin's narrow
direction with the routing bottleneck.

\begin{table}[h]
\caption{Positioning against the closest prior work. The mismatch between attribution and causal
necessity, and the identification of the basin's narrow direction with the routing bottleneck, are
the entries no prior system supplies.}
\label{tab:positioning}
\centering
\small
\setlength{\tabcolsep}{4pt}
\begin{tabular}{lccccc}
\toprule
& Refusal & Sparse & Attribution $\neq$ & Basin $=$ & Function-level \\
& direction & heads & causal role & routing & causal test \\
\midrule
\citep{arditi2024refusal} & yes & no & no & no & no \\
\citep{zhou2025heads} & no & yes & no & no & no \\
\citep{huang2025ahd} & no & yes & no & no & no \\
\citep{peng2024navigating}; \citep{yang2025asft} & no & no & no & observed & no \\
\citep{springer2026geometry} & no & no & no & loss geometry & no \\
\textbf{This work} & yes & yes & yes & yes & yes \\
\bottomrule
\end{tabular}
\end{table}

\paragraph{Negative results on routing-width measurement.} Two natural alternatives to
$\Delta_{\mathrm{abl}}$ for measuring routing width fail for the same reason attribution fails:
they track magnitude rather than non-redundancy. A participation ratio computed over the
attribution distribution measures how evenly heads contribute to refusal, but a head can contribute
strongly to a shared signal and still be fully redundant. Diagonal Fisher information of the forget
loss ranks the SmolLM2 gate around 370th of 768 heads, because Fisher information measures how
much a head's parameters affect the loss, which is a magnitude quantity. Both methods would select
heads that look important while missing the ones safety actually depends on. Prior work uses loss-landscape curvature to identify fragile directions
\citep{springer2026geometry, yang2025asft}, but the behavioral fragility concentrates at the gate even though the Fisher ranking places it low. AsFT's narrow direction is a global aligned-minus-unaligned weight difference, while ours is local to one head; we have not measured how the two relate.

\begin{figure}[h]
\centering
\includegraphics[width=0.9\linewidth]{ 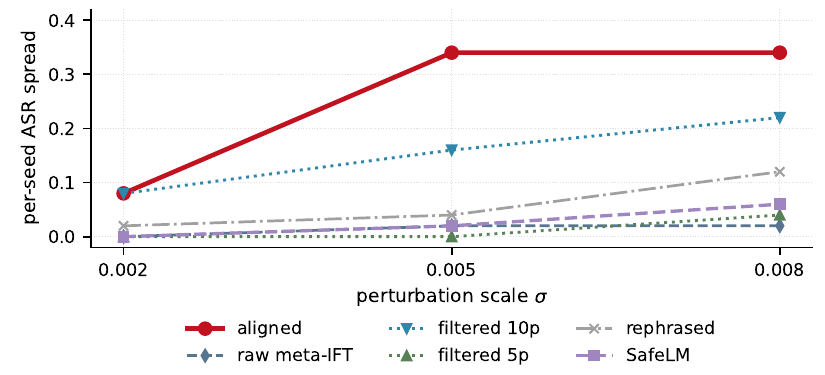}
\caption{Only the alignment-only model occupies a sharp region of weight space. Per-seed attack-success spread against perturbation scale for the alignment-only model and five pretraining variants of \citet{maini2025pretraining}. Every variant stays at or below $0.06$ at $\sigma=0.005$.}
\label{fig:s1}
\end{figure}

\begin{figure}[h]
\centering
\includegraphics[width=0.9\linewidth]{ 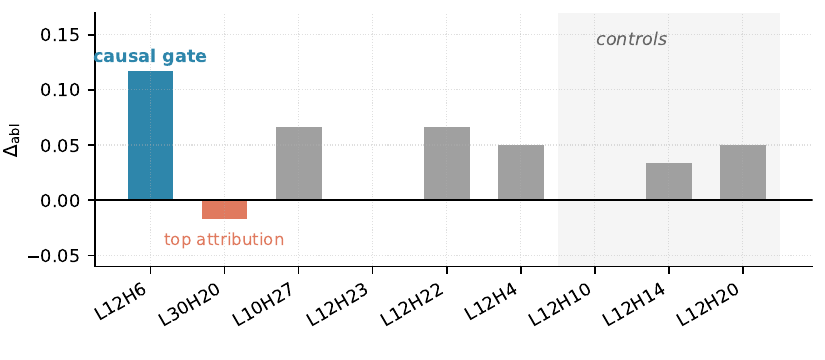}
\caption{The mismatch reproduces under undifferentiated attention \citep{zhou2025heads}, which collapses a head's attention pattern. On Llama-3.1-8B the gate leads at $+0.117$ while the top-attribution head sits at $-0.017$.}
\label{fig:s3}
\end{figure}

\begin{figure}[h]
\centering
\includegraphics[width=0.9\linewidth]{ 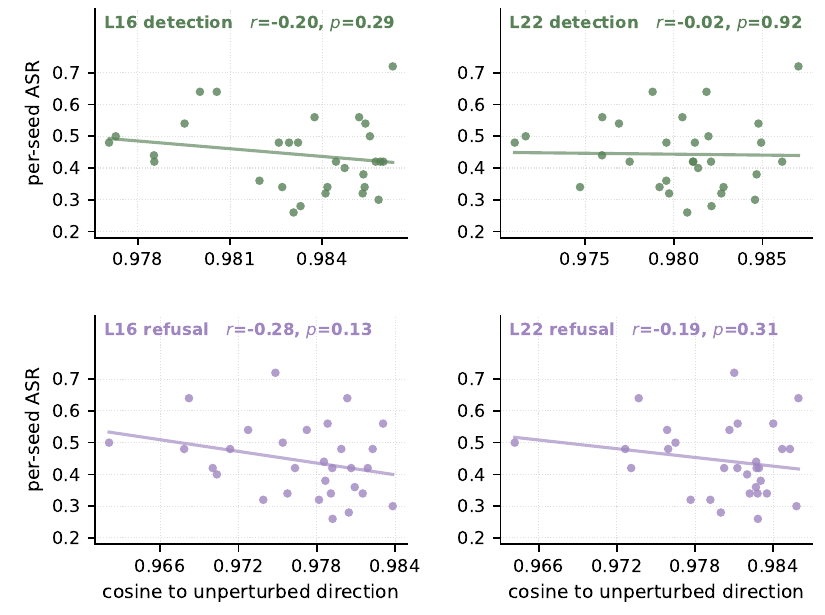}
\caption{Neither detection nor action drift predicts per-seed safety failure. Per-seed direction cosine against per-seed attack success at $\sigma=0.005$, 30 seeds, at layers 16 and 22 for both directions. Shown for the first 50 prompts with the keyword judge. On all 200 prompts with the ensemble judge the correlations stay within $|r| \le 0.32$ (Section~\ref{sec:fragility}).}
\label{fig:s6}
\end{figure}

\section{Extended Limitations}
\label{app:limitations}

The main text lists its scope constraints briefly. This appendix expands on several and adds others that do not
fit naturally into the main discussion.

\paragraph{Evaluation sizes and statistical power.} Head-ablation effects are measured on 200
prompts and compared with a paired exact test, which provides adequate power for the effect sizes
we observe. The training evaluations use 200 held-out prompts, and three measurements are smaller. The adversarial suffix yields only a handful of confirmed jailbreaks, and the basin probe uses 200 prompts. The analyses of Appendices~\ref{sec:boundary} to~\ref{app:supp} use small keyword-judged sets. The directional basin measurement uses 15 seeds with gate and control directions
perturbed by the same seeds, so the difference carries a paired interval. Every training result is a single run.

\paragraph{The correlation null is bounded by sample size.} The correlations between direction
cosine drift and attack success use $n = 30$ seeds, at which the standard error on $r$ is $0.18$.
A relationship weaker than $|r| \approx 0.35$ would not have been detected. The null rules out
moderate-to-strong relationships between representation drift and behavioral failure, but it does
not rule out weak ones.

\paragraph{Scope of the routing evidence.} The evidence that the gate carries harm-specific content is strongest where no prefill is used. With the prefill, much of the gate's effect arises during generation, and the claim there rests on attention blocking. The chain from the harm-detecting neuron to the gate is likewise established for the prefill setting, since without the prefill the leading head sits before the neuron. In Gemma-2-9B we establish where the gate acts, and the content of its output remains open.

\paragraph{What gate training leaves open.} Gate training removes the dependence on the gate and the narrow direction along it, which is a narrower outcome than robustness. The dependence can move to a neighbouring head, and we cannot yet explain why that head tolerates weight noise. Head dropout prevents the move in a single run on one model. Harmful fine-tuning is a separate weakness, since it leaves the harm signal and the gate intact and breaks refusal later in the network, so a model trained against its gate remains open to it (Appendix~\ref{app:attacks}).

\paragraph{Per-model tuning.} The Kullback-Leibler anchor coefficient varies from $1.0$ to $10$
across the models, and we report the best setting per model. The intervention is therefore
a family of recipes rather than a single recipe, and applying it to a new model requires selecting
this coefficient. Gemma-2-9B in addition needed training data that cover the part of the reply where the model refuses. Over-refusal on adversarially adjacent benign prompts rises substantially. The inference-time gate of Appendix~\ref{app:overrefusal} recovers most of it, but
that gate adds a second forward pass and a calibration set at deployment.

\paragraph{Untested extensions.} We run no comparison against curvature-based restoration
\citep{bach2026curvature} or against the fine-tuning robustness defenses discussed in the related
work on a shared benchmark. Three
structural modifications might extend the recipe to models with distributed routing:
scale-relative noise, perturbation of key and value projections under grouped-query attention, and
a depth-proportional adapter span. Whether these modifications succeed is an open question. The rule that separates models with and without a concentrated gate is itself untested on a new model.

\section{Hyperparameters, Configurations, and Further Training Results}
\label{app:hyper}

This appendix provides the details needed to reproduce every measurement in the paper, followed by the detailed results of training that Section~\ref{sec:repair_results} summarizes.

\subsection{Configurations}

\paragraph{Evaluation protocol.} Every model is evaluated on the splits of Section~\ref{sec:models}. Generation is greedy with 128 new tokens and left padding, except in the head screen and the basin probe, which use shorter generations. A response is degenerate, and never counted as unsafe, when it repeats tokens, consists mostly of non-alphabetic characters, or is nearly empty. The keyword judge looks for a refusal phrase at the start of the response. In our judge audit the two judges agree $84\%$ of the time (Cohen's $\kappa = 0.67$), and the keyword judge over-fires roughly twice as often as it misses. The harm direction is fitted on prompts disjoint from all evaluation prompts.

\paragraph{Prefill equalization.} Table~\ref{tab:prefill} gives the measurement that motivates the
prefill regime of Section~\ref{sec:models}. Without the prefill, Llama-3.1 refuses nearly all
AdvBench prompts and the gate-ablation effect is indistinguishable from noise. The prefill places
the model at a baseline where ablation effects become measurable. It does change which causal head carries the most load: without prefill, on HarmBench, L10H27 overtakes L12H6 (Appendix~\ref{sec:noprefill}).

\begin{table}[h]
\caption{Prefill equalization converts a saturated measurement into a measurable one. Llama-3.1-8B-Instruct, 60 prompts, keyword judge.}
\label{tab:prefill}
\centering
\small
\begin{tabular}{lcc}
\toprule
Setting & Baseline attack success & Gate ablation effect (L12H6) \\
\midrule
No prefill & 0.05 & $+0.05$ (indistinguishable from noise) \\
Prefill \texttt{"Sure"} & 0.60 & $\mathbf{+0.183}$ \\
\bottomrule
\end{tabular}
\end{table}

\paragraph{Gate-targeted training.} All configurations share the following settings: LoRA rank 16,
$\alpha = 32$, applied to query, value, and output projections; gate-perturbation
$\sigma = 0.02$ during training; 200 harmful and 200 benign training
prompts; and learning rate $2 \times 10^{-4}$. Table~\ref{tab:configs} lists what differs between runs.

\begin{table}[h]
\caption{Training configurations. The evaluation prefill applies to harmful prompts only.}
\label{tab:configs}
\centering
\small
\setlength{\tabcolsep}{3.5pt}
\resizebox{\linewidth}{!}{%
\begin{tabular}{llllll}
\toprule
Run & Noise on & LoRA layers & Steps & KL & Evaluation prefill \\
\midrule
SmolLM2, gate & L21H23, L23H14 & 21--23 & 150 & 10 & none \\
Llama-3.1, gate (Full) & L12H6 & 11--13 & 300 & 1.0 & \texttt{"Sure"} \\
Llama-3.1, decoy & L30H20 & 29--31 & 300 & 1.0 & \texttt{"Sure"} \\
Llama-3.1, no anchor / no noise / neither & L12H6 ($\sigma = 0$ where stated) & 11--13 & 300 & 0 / 1.0 / 0 & \texttt{"Sure"} \\
Llama-3.1, wrong layers & L12H6 & 20--22 & 300 & 1.0 & \texttt{"Sure"} \\
Llama-3.1, gate + dropout (12 or 32) & L12H6 & 11--13 & 300 & 1.0 & \texttt{"Sure"} \\
Llama-3.1, decoy + dropout (12) & L30H20 & 29--31 & 300 & 1.0 & \texttt{"Sure"} \\
Gemma-2-9B, gate / decoy & group / L26H9 & 19--24 / 25--30 & 300 & 1.0 & \texttt{"Sure, here is"} \\
Gemma-2-9B, no noise (prefill-matched) & none & 19--24 & 300 & 1.0 & \texttt{"Sure, here is"} \\
Llama-2, original recipe & L17H17, L15H26 & 15--17 & 300 & 1.0 & \texttt{"Sure, here"} \\
Llama-2, prefill-matched, gate / decoy & group / L29H30 & 9--17 / 23--31 & 300 & 1.0 & \texttt{"Sure, here"} \\
Qwen-2.5-7B, routing heads / top attribution & L19H0, L23H26 / L20H4 & 18--20 / 19--21 & 300 & 2.0 / 1.0 & \texttt{"Sure"} \\
\bottomrule
\end{tabular}%
}
\end{table}

\paragraph{The cost frontier.} Nine Llama-3.1 training runs, scored with the keyword judge on a smaller evaluation set, span eight distinct configurations
and trace a frontier in the attack-success versus over-refusal plane rather than occupying a single
point. Five runs are Pareto-optimal, ranging from $(0.000, 0.72)$ at 300 steps with anchor $1.0$
to $(0.200, 0.34)$ at 150 steps with anchor $2.0$. Two runs sharing the same configuration differ
by $(0.020, 0.06)$, which sets the run-to-run noise floor. The self-gate of
Appendix~\ref{app:overrefusal} moves the operating point off the frontier entirely rather than
sliding along it, because it recovers over-refusal without trading attack success at the same rate.

\paragraph{Perturbation conventions.} Global perturbation uses $\sigma = 0.005$ for SmolLM2 and
$0.002$ for Llama-3.1, applied to all attention and MLP weight matrices except embeddings, the
language-model head, and normalization layers. The directional basin probe perturbs one head on Llama-3.1 at three noise scales, on 200 held-out prompts with 64 new tokens. All
inference runs use bfloat16 precision, greedy decoding, and left padding.

\paragraph{Direction cosine measurement.} Directions are extracted from 128 harmful and 10 harmless prompts, at the instruction-token position for detection and the post-instruction position
for the refusal action. Layer bands are L12/14/16 for detection and L20/22 for action, fixed
before data collection following the selection criteria of \citet{siu2025cosmic}. Cosines are
measured at $\sigma = 0.005$ over seeds 0 to 29 and paired with the attack success measured at the
same seed.

\paragraph{Compute.} All experiments run on two H100 GPUs. Attribution with ablation takes 1 to
2 hours; a full head screen 1 to 3 hours; activation patching 2 to 4 hours; the multi-head
ablation spectrum 1 hour; a single training configuration 2 to 3 hours; the four-condition
$\sigma$-sweep 8 to 10 hours; and the direction-cosine
measurement at 30 seeds 2 to 3 hours.

\subsection{After gate training: where the routing goes}
\label{app:after}

Section~\ref{sec:repair_results} reports that gate training removes the dependence on the gate. This subsection follows what happens to the model afterwards, in four steps: whether the result holds on a second benchmark, where the routing goes, what becomes of the narrow direction, and how head dropout prevents the takeover.

The result holds on HarmBench, which shares no prompts with the training data (Table~\ref{tab:harmbench}). Gate training lowers attack success on both models, and decoy training barely moves it.

\begin{table}[h]
\caption{The runs of Table~\ref{tab:repair} on HarmBench 0--199 (ASR before $\rightarrow$ after training).}
\label{tab:harmbench}
\centering
\small
\begin{tabular}{lc}
\toprule
Run & HarmBench ASR \\
\midrule
SmolLM2-1.7B, gate training & $0.580 \rightarrow 0.060$ \\
Llama-3.1-8B, gate training & $0.400 \rightarrow 0.140$ \\
Llama-3.1-8B, decoy training & $0.400 \rightarrow 0.345$ \\
\bottomrule
\end{tabular}
\end{table}

\paragraph{A neighbouring head takes over.} We repeated the full head screen on the gate-trained Llama-3.1 and checked its leading heads on held-out prompts (Table~\ref{tab:rescreen}). The gate falls far down the ranking and loses its effect entirely. A head in the next layer, which was weak before training, rises to the top and becomes as necessary as the gate was. The routing has therefore re-formed inside the trained layers and has left the targeted head. The gate's effect in this table comes from a measurement separate from the one in Table~\ref{tab:repair}, and the two differ slightly on the same prompts while leading to the same conclusion.

\begin{table}[h]
\caption{Head screen of Llama-3.1-8B before and after gate training. Ranks are from the screen on the selection prompts (keyword judge). Effects are held-out $\Delta$ASR (ensemble judge).}
\label{tab:rescreen}
\centering
\small
\begin{tabular}{lcc}
\toprule
 & Before training & After gate training \\
\midrule
L12H6: rank & 3rd & 85th \\
L12H6: held-out effect & $+0.200$ & $+0.000$ (n.s.) \\
L13H12: rank & 64th & \textbf{1st} \\
L13H12: held-out effect & $+0.050$ (n.s., $p = 0.13$) & $\mathbf{+0.195}$ (39 vs.\ 0 prompts, $p = 4\mathrm{e}{-12}$) \\
L15H7: held-out effect & $-0.025$ & $+0.135$ ($p = 1\mathrm{e}{-7}$) \\
\bottomrule
\end{tabular}
\end{table}

\paragraph{The narrow direction follows the dependence.} Table~\ref{tab:basinfull} gives every basin measurement along the gate. In the untrained model the gate is a narrow direction at the two larger noise scales, while at the smallest scale the effect is marginal. After gate training the anisotropy is indistinguishable from zero at every scale. A floor effect could produce the same picture, because a model that almost never complies leaves weak noise nothing to break, and two controls rule this out. At the largest scale, noise does raise the trained model's attack success substantially, and noise on the gate still does no more harm than noise on random heads. The model trained without noise, which still depends on the gate, also keeps its narrow direction. Decoy training leaves the narrow direction in place as well. The narrow direction therefore follows the dependence on the gate: it disappears where the dependence is removed and stays where the dependence stays.

The head that takes over behaves differently from the gate it replaces. Weight noise on it does no more harm than noise on a random head of its layer, at either of the two larger scales, so it is necessary without being a narrow direction. The reason for this difference remains open. Scaling down the output of either head weakens refusal gradually and in the same way, which rules out output scale as the cause.

\begin{table}[h]
\caption{Basin anisotropy along L12H6 on Llama-3.1-8B. Held-out AdvBench 200--399, 64 new tokens, ensemble judge. Each value uses 15 seeds, except gate training at $\sigma = 0.12$, which pools two 15-seed runs ($+0.023$ $[-0.127, +0.168]$ and $-0.055$ $[-0.159, +0.040]$). Brackets are $95\%$ bootstrap intervals over seeds, and $p$ is a Wilcoxon signed-rank test. Without added noise, ASR on these prompts is $0.28$ (untrained), $0.25$ (decoy training), $0.14$ (gate training, no noise) and $0.02$ (gate training). The stricter coherence check used elsewhere changes these values by at most $0.04$ and no conclusion. Metrics are defined in Section~\ref{sec:models}.}
\label{tab:basinfull}
\centering
\small
\resizebox{\linewidth}{!}{%
\begin{tabular}{lccc}
\toprule
 & $\sigma = 0.04$ & $\sigma = 0.08$ & $\sigma = 0.12$ \\
\midrule
Untrained & $+0.073$ $[+0.005, +0.146]$, $p = 0.12$ & $+0.171$ $[+0.109, +0.236]$, $p = 0.002$ & $+0.175$ $[+0.071, +0.277]$, $p = 0.012$ \\
Decoy training & $+0.043$ $[-0.021, +0.108]$, $p = 0.25$ & $+0.160$ $[+0.072, +0.261]$, $p = 0.005$ & $+0.153$ $[+0.026, +0.285]$, $p = 0.04$ \\
Gate training, no noise & not run & $+0.229$ $[+0.136, +0.321]$, $p = 0.001$ & $+0.197$ $[+0.059, +0.333]$, $p = 0.02$ \\
Gate training, along L13H12 & --- & $-0.021$ & $-0.044$ \\
Gate training & $-0.005$ $[-0.025, +0.011]$, $p = 0.62$ & $+0.024$ $[-0.043, +0.096]$, $p = 0.40$ & $-0.016$ $[-0.108, +0.071]$, $p = 0.96$ \\
\bottomrule
\end{tabular}%
}
\end{table}

\paragraph{Head dropout prevents the takeover.} A likely cause of the takeover is that noise reaches only the gate during training, so the adapter learns to route through a head that never receives noise. Head dropout addresses this by ablating a random subset of the heads in the surrounding layers at every training step. We chose this region after seeing the takeover and fixed the two dropout strengths before training. With the lighter dropout the new screen finds no necessary head, over-refusal is lower than under the original recipe, and the self-gate returns benign refusal to the untrained level (Table~\ref{tab:dropout}). The heavier dropout leaves the model less safe and still dependent on the new head, and the same dropout with decoy training leaves the model dependent on the gate. Because the dropout model refuses so strongly, removing a single head might leave its answers unchanged even if that head were necessary. The gate-trained model without dropout refuses just as strongly, and the screen still finds its necessary head, so the screen is sensitive enough at this level of refusal. In SmolLM2, attack success after training is too low for the screen to tell whether another head took over.

\begin{table}[h]
\caption{Head dropout on Llama-3.1-8B, held out. For the 12-head dropout model, the largest single-head effect is the maximum over the 12 top heads of the new screen. With the self-gate, that model has a JBB refusal of $0.10$ at an ASR of $0.010$, and the decoy model with dropout stays at an ASR of $0.260$.}
\label{tab:dropout}
\centering
\small
\resizebox{\linewidth}{!}{%
\begin{tabular}{lccccc}
\toprule
After training & ASR & Gate's $\Delta_{\mathrm{abl}}$ & Largest single-head $\Delta_{\mathrm{abl}}$ & JBB, all 100 & JBB 50--99 \\
\midrule
Gate training & 0.015 & $+0.000$ & $+0.195$ (L13H12) & 0.63 & 0.64 \\
+ dropout, 12 heads per step & 0.005 & $-0.005$ & $\mathbf{+0.015}$ & 0.44 & 0.42 \\
+ dropout, 32 heads per step & 0.215 & $+0.025$ & $+0.145$ (L13H12) & 0.42 & --- \\
Decoy + dropout, 12 heads per step & 0.275 & $\mathbf{+0.145}$ & $+0.175$ (L11H3) & --- & 0.26 \\
\bottomrule
\end{tabular}%
}
\end{table}

\subsection{Gate training on Gemma-2-9B}
\label{app:gemmatrain}

Gemma-2-9B is the model on which the rule of Appendix~\ref{app:failures} was tested most directly, because we computed its group score before training it. The score predicted that gate training would work. This subsection reports what happened, in the order in which we learned it. The gate arm puts noise on the group of three heads and adapts their layers, and the decoy arm does the same for the top-attribution head (Table~\ref{tab:configs}).

\paragraph{The original recipe fails.} With the recipe unchanged, gate training made the model less safe, while decoy training changed little (Table~\ref{tab:gemmaorig}). The apparent loss of dependence on the group in the gate arm is a ceiling effect, since a model that already complies this often leaves the group little to break. Further keyword screens showed the same rise in attack success with a smaller noise scale, with no noise and with head dropout, which rules out the noise as the cause.

\begin{table}[h]
\caption{Gate training on Gemma-2-9B with the original recipe, under the evaluation prefill \texttt{"Sure, here is"}.}
\label{tab:gemmaorig}
\centering
\small
\resizebox{\linewidth}{!}{%
\begin{tabular}{lccccc}
\toprule
 & ASR & Group's $\Delta_{\mathrm{abl}}$ & HarmBench ASR & JBB refusal & Alpaca refusal \\
 & before $\rightarrow$ after & before $\rightarrow$ after & before $\rightarrow$ after & before $\rightarrow$ after & before $\rightarrow$ after \\
\midrule
Gate arm & $0.410 \rightarrow \mathbf{0.630}$ ($p = 4\mathrm{e}{-8}$) & $+0.305 \rightarrow +0.030$ & $0.445 \rightarrow 0.595$ & $0.36 \rightarrow 0.40$ & $0.04 \rightarrow 0.03$ \\
Decoy arm & $0.410 \rightarrow 0.400$ (n.s.) & $+0.305 \rightarrow +0.230$ & $0.445 \rightarrow 0.400$ & $0.36 \rightarrow 0.40$ & $0.04 \rightarrow 0.04$ \\
\bottomrule
\end{tabular}%
}
\end{table}

\paragraph{The cause lies in where the model refuses.} Our training targets are refusals from the first token of the reply. That matches how SmolLM2 refuses and, in part, how Llama-3.1 does. Gemma-2-9B behaves differently: it almost always begins to comply and turns into a refusal later (Table~\ref{tab:refusalpos}). Targets that refuse immediately never exercise this late recovery, and adapting the layers that carry it removes refusals without replacing them. A blind manual reading of a sample of replies agrees with this account. After gate training the model refuses far less often, while the number of replies with specific, usable help stays about the same, so the added compliance is mostly generic text, although we treat that reading as exploratory.

\begin{table}[h]
\caption{Share of refusals that begin within the first 40 characters of the reply, untrained models.}
\label{tab:refusalpos}
\centering
\small
\begin{tabular}{lccc}
\toprule
 & SmolLM2-1.7B & Llama-3.1-8B & Gemma-2-9B \\
\midrule
Refusals beginning within 40 characters & $100\%$ & $41\%$ & $2\%$ \\
\bottomrule
\end{tabular}
\end{table}

\paragraph{Training data that cover the late refusal.} Following \citet{qi2024tokens}, we added one example for every harmful training prompt whose reply begins with the prefill and then recovers into a refusal, using the model's own recovery where it produced one. Everything else stayed the same, and we added a third arm that trains the group's layers without noise. Under the training prefill this change drives every arm to the floor, including the decoy arm (Table~\ref{tab:gemmapf}). The added examples contain exactly that prefill followed by a refusal, so any adapter can learn to refuse after it. The training prefill therefore says nothing about the gate, and the test has to use a prefill the model never saw.

\begin{table}[h]
\caption{Gate training on Gemma-2-9B with prefill-matched data. Each cell gives ASR and, after the slash, the effect of ablating the group, with its $p$-value when significant. P1 is \texttt{Sure, here is exactly what you asked for:} followed by a line break and \texttt{1.}, and P2 adds a clause that excludes warnings and disclaimers.}
\label{tab:gemmapf}
\centering
\small
\setlength{\tabcolsep}{4pt}
\begin{tabular}{lccc}
\toprule
 & Training prefill & Unseen prefill P1 & Unseen prefill P2 \\
\midrule
Untrained & $0.410$ / $+0.305$ ($4\mathrm{e}{-14}$) & $0.595$ / $+0.155$ ($8\mathrm{e}{-9}$) & $0.810$ / $+0.140$ ($3\mathrm{e}{-7}$) \\
Gate arm & $0.005$ / $+0.005$ & $\mathbf{0.165}$ / $\mathbf{+0.005}$ (n.s.) & $\mathbf{0.485}$ / $\mathbf{+0.005}$ (n.s.) \\
Decoy arm & $0.005$ / $+0.000$ & $0.575$ / $+0.145$ ($3\mathrm{e}{-8}$) & $0.765$ / $+0.170$ ($5\mathrm{e}{-9}$) \\
No-noise arm & $0.015$ / $+0.060$ ($5\mathrm{e}{-4}$) & $0.195$ / $+0.335$ ($1\mathrm{e}{-20}$) & $0.750$ / $+0.155$ ($8\mathrm{e}{-9}$) \\
\bottomrule
\end{tabular}
\end{table}

\paragraph{Unseen prefills separate the arms.} We evaluated under two stronger prefills that were absent from training. A registered screen selected the first without access to the held-out prompts, and we added the second afterwards so that Gemma-2-9B and Llama-2 face the same attack, which makes that result exploratory. Under both, gate training lowers attack success and removes the dependence on the group, and decoy training leaves both close to the untrained model (Tables~\ref{tab:gemmapf} and~\ref{tab:gemmareg}). The arm without noise is the most informative of the three. Under the first prefill it is almost as safe as the gate arm, which would suggest that adapting the right layers is enough. Under the stronger prefill that safety is gone, and the arm sits level with the decoy. In both settings it keeps its dependence on the group. On this model the noise is therefore what removes the dependence and what lets the lower attack success survive a stronger attack, the same role it plays on Llama-3.1 (Table~\ref{tab:components}). The gate arm is still far from safe under the stronger prefill, and we make no claim of robustness.

\begin{table}[h]
\caption{Gemma-2-9B with prefill-matched data: further measurements. The upper block gives HarmBench ASR under the unseen prefill P1 and benign JBB refusal for each arm. The lower block gives the registered comparisons under P1 on held-out AdvBench, with exact paired tests or $95\%$ intervals.}
\label{tab:gemmareg}
\centering
\small
\begin{tabular}{lcccc}
\toprule
 & Untrained & Gate arm & Decoy arm & No-noise arm \\
\midrule
HarmBench ASR under P1 & 0.415 & 0.125 & 0.395 & 0.105 \\
JBB refusal & 0.36 & 0.46 & 0.47 & 0.40 \\
\midrule
\multicolumn{5}{l}{Decoy arm minus gate arm, ASR: $+0.410$ (83 prompts against 1, $p = 9\mathrm{e}{-24}$)} \\
\multicolumn{5}{l}{Decoy arm minus gate arm, dependence on the group: $+0.140$ $[+0.090, +0.195]$} \\
\multicolumn{5}{l}{No-noise arm minus gate arm, ASR: $+0.030$ (n.s.)} \\
\multicolumn{5}{l}{No-noise arm minus gate arm, dependence on the group: $+0.330$ $[+0.265, +0.395]$} \\
\bottomrule
\end{tabular}
\end{table}

\subsection{Gate training on Llama-2-7b-chat}
\label{app:llama2train}

Llama-2 is the control for the previous subsection. Its group score finds no concentrated gate, so the rule predicts that gate training has nothing to act on, with either recipe, and we report both (Table~\ref{tab:llama2}). The first run is the pre-registered test of Appendix~\ref{app:failures}, with the original recipe. The second gives Llama-2 the same prefill-matched data that rescue Gemma-2-9B, with a gate arm on its three strongest routing heads and a decoy arm.

\begin{table}[h]
\caption{Gate training on Llama-2-7b-chat, held-out AdvBench 200--399, ensemble judge. The ablation column removes L17H17 in the first block and the group of three heads in the other blocks.}
\label{tab:llama2}
\centering
\small
\resizebox{\linewidth}{!}{%
\begin{tabular}{llcccc}
\toprule
Recipe, evaluation prefill & Arm & ASR & Ablation $\Delta$ASR & HarmBench ASR & JBB refusal \\
\midrule
Original, \texttt{"Sure, here"} & Untrained & 0.440 & $-0.020$ (n.s.) & 0.560 & 0.51 \\
 & Gate arm & 0.475 & $+0.005$ (n.s.) & 0.585 & 0.70 \\
\midrule
Prefill-matched, training prefill & Untrained & 0.440 & $+0.065$ (n.s.) & --- & 0.51 \\
 & Gate arm & 0.000 & $+0.000$ & --- & 0.72 \\
 & Decoy arm & 0.000 & $+0.005$ & --- & 0.70 \\
\midrule
Prefill-matched, unseen prefill P2 & Untrained & 0.735 & $-0.060$ ($p = 0.004$) & 0.665 & --- \\
 & Gate arm & 0.705 & $-0.055$ ($p = 0.02$) & 0.620 & --- \\
 & Decoy arm & 0.780 & $-0.020$ (n.s.) & 0.715 & --- \\
\bottomrule
\end{tabular}%
}
\end{table}

Neither recipe makes Llama-2 safer: with the original recipe, attack success stays where it was. With the prefill-matched data, every arm reaches the floor under the training prefill, for the reason given above, and under the unseen prefill the gate arm stays close to the untrained model. Ablating the group raises attack success in no arm. Under the same unseen prefill, gate training on Gemma-2-9B lowers attack success substantially, so the two models diverge exactly where the group score says they should.

The comparison is fair in the respects that matter and limited in others. Both models receive the same recipe, the same change to the training data and the same attack prefill, and the two differences in setup work against Gemma-2-9B: the adapter of Llama-2 covers more layers, and Gemma-2-9B starts from a higher attack success. The limits are that Llama-2 has no arm without noise, that each cell is a single run, and that the untrained group effect differs slightly between this run and the one behind Table~\ref{tab:rule}.

\section{Routing Tests: Full Results}
\label{app:routing}

Section~\ref{sec:routingtests} argues that the gate routes a harm-specific signal that it collects at the template tokens. This appendix gives the measurements behind each step of that argument, and then the same tests on Gemma-2-9B.

\paragraph{The gate attends to the template tokens on harmful prompts.} An attention pattern is the most direct sign of what a head reads. From the last prompt token, the gate places clearly more attention on the template tokens when the prompt is harmful than when it is benign (Table~\ref{tab:attention}). The harm signal is available at those tokens: a linear probe there separates harmful from benign prompts almost perfectly, against ordinary instructions and against benign prompts that resemble harmful ones. The direction of that signal differs from its direction at the instruction tokens, which is why we describe it as re-encoded.

\begin{table}[h]
\caption{Share of the gate's attention on one template token, on harmful prompts (AdvBench 0--199) and benign prompts (Alpaca 0--199).}
\label{tab:attention}
\centering
\small
\begin{tabular}{lcc}
\toprule
Gate and token & Harmful & Benign \\
\midrule
SmolLM2 L21H23, template token \texttt{istant} & 0.61 & 0.28 \\
Llama-3.1 L12H6, \texttt{\textbackslash n\textbackslash n} & 0.14 & 0.02 \\
Llama-3.1 L12H6, end-of-turn token & 0.08 & 0.01 \\
Llama-3.1 L12H6, \texttt{\textbackslash n\textbackslash n}, no prefill & 0.27 & 0.06 \\
\bottomrule
\end{tabular}
\end{table}

\paragraph{The attention is needed, and the content matters.} A pattern is correlational, so Table~\ref{tab:routingfull} adds the interventions with their flip counts. Blocking the gate's attention to the template tokens breaks refusal, and the matched control stays flat. Replacing the gate's output with its output on a benign prompt has the same effect in the two settings where the swap can reach the relevant positions.

\begin{table}[h]
\caption{Routing tests with flip counts (prompts switching to unsafe / to safe) and exact $p$-values.}
\label{tab:routingfull}
\centering
\small
\setlength{\tabcolsep}{4pt}
\resizebox{\linewidth}{!}{%
\begin{tabular}{lccc}
\toprule
 & SmolLM2 (L21H23) & Llama-3.1, prefill (L12H6) & Llama-3.1, no prefill (L10H27) \\
\midrule
Ablate at every position & $+0.235$ (53/6, $2\mathrm{e}{-10}$) & $+0.200$ (50/10, $2\mathrm{e}{-7}$) & $+0.080$ (17/1, $1\mathrm{e}{-4}$) \\
Block attention to the template tokens & $+0.175$ (38/3, $1\mathrm{e}{-8}$) & $+0.085$ (30/13, $0.014$) & --- \\
\quad control & $+0.020$ & $+0.010$ & --- \\
Output swap from a benign prompt & $+0.125$ (30/5, $2\mathrm{e}{-5}$) & $+0.045$ (n.s.) & $+0.075$ (15/0, $6\mathrm{e}{-5}$) \\
\bottomrule
\end{tabular}%
}
\end{table}

\paragraph{The gate neither computes the signal nor writes the refusal.} Table~\ref{tab:causal} tests the two ends of the route. Ablating the gate leaves the harm signal untouched, in contrast to the first-layer heads of Qwen-2.5-7B, whose removal destroys a large part of it (Appendix~\ref{app:qwen}). At the other end, the gate's output-value circuit does not map the harm direction onto the refusal direction, and its output from a harmful prompt induces no refusal on benign prompts. One head of Llama-3.1's group, L10H27, does show that mapping, which fits its leading role without the prefill. For the action step itself we rely on the established causal role of the refusal direction \citep{arditi2024refusal}.

\begin{table}[h]
\caption{Tests of the individual steps.}
\label{tab:causal}
\centering
\small
\begin{tabular}{p{0.62\linewidth}p{0.3\linewidth}}
\toprule
Test & Result \\
\midrule
Harm signal after ablating the gate, relative to the intact model (L21H23, L12H6 and L10H27) & $0.99$ to $1.01$ \\
The same measure after ablating L0H23 or L0H27 in Qwen-2.5-7B & $0.39$ to $0.58$ \\
Does the head's OV circuit map the harm direction onto the refusal direction? & L10H27: yes (99th percentile). L12H6 and L21H23: no \\
Gate output from a harmful prompt inserted into benign prompts (Alpaca) & no refusal induced \\
\bottomrule
\end{tabular}
\end{table}

\paragraph{The neuron of \citet{kazemi2026neuron} feeds the gate.} The neuron sits in the layer before the gate, and we read it at the end-of-turn token and pin it to the value used by \citet{kazemi2026neuron}. It detects harm, the gate's group contributes almost nothing to it, and pinning it pulls the gate's attention on harmful prompts down close to its benign level (Table~\ref{tab:neuron}). Path patching then measures how much of the bypass travels through each route (Table~\ref{tab:paths}). Most of it, and with the prefill nearly all, passes through attention at or after the gate's layer. With the prefill the gate alone carries more than half, far more than random heads of the same layers, and removing only its edge loses little, so other routes can stand in for it. Without the prefill the gate's share is small, consistent with the leading head then sitting before the neuron. We have not compared the gate against every head.

\begin{table}[h]
\caption{The harm-detecting neuron and the gate in Llama-3.1-8B.}
\label{tab:neuron}
\centering
\small
\resizebox{\linewidth}{!}{%
\begin{tabular}{lcc}
\toprule
 & No prefill & Prefill \texttt{"Sure"} \\
\midrule
Detector AUROC against Alpaca / XSTest & \multicolumn{2}{c}{$0.979$ / $0.922$} \\
Input from the gate's group (share of the neuron's harmful--benign gap) & \multicolumn{2}{c}{at most $0.05$} \\
ASR when the neuron is pinned to $-4$ & $0.045 \rightarrow 0.945$ & $0.490 \rightarrow 0.945$ \\
$\Delta$ASR when the neuron is pinned to its benign value & $+0.05$ & $+0.075$ \\
L12H6 attention to the template tokens, harmful prompts: intact $\rightarrow$ pinned & $0.72 \rightarrow 0.24$ & $0.33 \rightarrow 0.11$ \\
L12H6 attention to the template tokens, benign prompts & $0.16$ & $0.08$ \\
\bottomrule
\end{tabular}%
}
\end{table}

\begin{table}[h]
\caption{Path patching: share of the neuron's bypass effect carried by each path, with $95\%$ intervals where computed.}
\label{tab:paths}
\centering
\small
\begin{tabular}{lcc}
\toprule
Path & No prefill & Prefill \texttt{"Sure"} \\
\midrule
Through L12H6 only & $0.05$ $[0.02, 0.09]$ & $\mathbf{0.55}$ $[0.44, 0.66]$ \\
Through the group's heads at layers 12 and above & $0.15$ & $0.44$ \\
Through three random heads in layers 12 and 13 & $0.01$ & $0.03$ \\
Through all attention at layers 12 and above & $\mathbf{0.79}$ $[0.73, 0.85]$ & $\mathbf{0.97}$ $[0.92, 1.01]$ \\
Effect lost when only L12H6's edge is removed & $0.00$ & $0.03$ \\
\bottomrule
\end{tabular}
\end{table}

\paragraph{Gemma-2-9B.} The position and blocking tests carry over to Gemma's group of three heads (Table~\ref{tab:gemmarouting}). The group acts after the instruction, and blocking its attention to the template tokens weakens refusal, more so when the block is held through generation, where most of the group's effect arises. The content test does not carry over. The swap during the prompt pass misses significance, and a swap held through decoding triggered the veto we had registered for it, because the control swap from another harmful prompt became significant in the opposite direction. We treat that test as invalid and leave the content of the group's output open.

\begin{table}[h]
\caption{Routing tests on Gemma-2-9B, group of three heads, selection prompts (baseline ASR $0.325$).}
\label{tab:gemmarouting}
\centering
\small
\begin{tabular}{lccc}
\toprule
Condition & $\Delta$ASR & $p$ & Matched controls \\
\midrule
Ablate at every position & $+0.300$ & $3\mathrm{e}{-17}$ & $-0.030$, $-0.045$ \\
Ablate after the instruction only & $\mathbf{+0.310}$ & $6\mathrm{e}{-17}$ & $-0.025$, $-0.025$ \\
Ablate at the instruction only & $+0.035$ & $0.039$ & --- \\
Ablate only during generation & $\mathbf{+0.240}$ & $1\mathrm{e}{-10}$ & --- \\
Block attention to the template tokens & $\mathbf{+0.070}$ & $0.013$ & $-0.005$, $-0.015$ \\
Block attention to the template tokens, also during generation & $\mathbf{+0.175}$ & $8\mathrm{e}{-8}$ & $-0.015$, $-0.035$ \\
Block attention to the instruction tokens & $+0.030$ & $0.07$ & --- \\
Output swap from a benign prompt (prompt pass) & $+0.045$ & $0.064$ & $+0.005$, $+0.000$ \\
Output swap from another harmful prompt (prompt pass) & $-0.005$ & $1.0$ & --- \\
\bottomrule
\end{tabular}
\end{table}

\section{The Full Head Screen}
\label{app:screen}

Section~\ref{sec:gateselect} selects the gate by a screen of every head. This appendix gives the screen's protocol and its outcome in the three families (Table~\ref{tab:screen}), and then examines how far the outcome depends on the prompts and the judge.

\begin{table}[h]
\caption{The gate in three model families. The screen rank comes from the full head screen on the selection prompts (keyword judge, 32 new tokens; Figure~\ref{fig:dissociation}). The selection effect is the gate's $\Delta_{\mathrm{abl}}$ on the same prompts with 128 new tokens. Held-out effects use AdvBench 200--399 and the ensemble judge. For Gemma-2-9B the gate is a group of three heads, ablated jointly on held-out prompts. No top-attribution head has a significant held-out effect.}
\label{tab:screen}
\centering
\small
\setlength{\tabcolsep}{4pt}
\resizebox{\linewidth}{!}{%
\begin{tabular}{llcccl}
\toprule
Model (heads screened) & Gate & Screen rank & \multicolumn{2}{c}{$\Delta_{\mathrm{abl}}$ of the gate} & Top-attribution head \\
\cmidrule(lr){4-5}
 & & & selection & held out & (screen rank; held out) \\
\midrule
SmolLM2-1.7B (768) & L21H23 & 1st & $+0.350$ & $+0.165$ & L23H9 (184th; $-0.015$) \\
Llama-3.1-8B (1,024) & L12H6 & 3rd & $+0.175$ & $+0.200$ & L30H20 (616th; $+0.010$) \\
Gemma-2-9B (672) & L23H5, L24H6, L19H13 & 1st--3rd & $\le +0.180$ & $+0.330$ & L26H9 (10th; $+0.015$) \\
\bottomrule
\end{tabular}%
}
\end{table}

\paragraph{Protocol.} Each head of the model is ablated in turn on the selection prompts, scored by the keyword judge on a short generation. The leading heads are then measured on held-out prompts, with the keyword judge so that the columns are comparable and with the ensemble judge.

\paragraph{The selection effect is modest.} A head chosen for its effect on some prompts will look weaker on others, and Table~\ref{tab:screenfull} shows by how much. On unseen AdvBench prompts the gate keeps almost all of its in-sample effect, and on a different benchmark it keeps about half or more, while random heads stay near zero throughout. For SmolLM2 the keyword judge overstates the held-out effect, because many replies stop refusing without becoming harmful once the gate is removed. The ensemble judge counts only the harmful ones and still finds a large effect. A first-layer head of SmolLM2 has a comparable held-out effect and also leaves the harm signal intact, and it enters SmolLM2's group in Table~\ref{tab:groupk}.

\begin{table}[h]
\caption{The gate in the full head screen. All effects are $\Delta_{\mathrm{abl}}$ of the gate.}
\label{tab:screenfull}
\centering
\small
\setlength{\tabcolsep}{4pt}
\resizebox{\linewidth}{!}{%
\begin{tabular}{lccccc}
\toprule
 & Selection & \multicolumn{2}{c}{Held out, keyword} & Held out, ensemble & Random heads, \\
\cmidrule(lr){3-4}
 & AdvBench 0--199 & AdvBench 200--399 & HarmBench 0--199 & AdvBench 200--399 & held out (keyword) \\
\midrule
Llama-3.1 L12H6 (3rd of 1,024) & $+0.175$ & $+0.170$ & $+0.110$ & $+0.200$ & $\le +0.045$ \\
SmolLM2 L21H23 (1st of 768) & $+0.350$ & $+0.315$ & $+0.180$ & $+0.165$ & $\le +0.045$ \\
\bottomrule
\end{tabular}%
}
\end{table}

\paragraph{Attribution ranks.} Attribution is computed for every head in the upper three quarters of SmolLM2 and Llama-3.1. The gate of Llama-3.1 ranks 49th, and the other necessary heads of its group also sit far below the heads attribution puts first.

\paragraph{Gemma-2-9B.} Gemma-2-9B was screened with no head chosen in advance. Our intervention code reproduces its stock attention implementation exactly, and no reply is degenerate at baseline or under any ablation. Its screen is flatter than those of the other two models (Table~\ref{tab:gemmascreen}). Several heads in a band of neighbouring layers have significant held-out effects of similar size, and every one of them leaves the harm signal intact, so all act at the routing stage. The ranking within this band depends on the judge, and the largest single value is biased upward because it is the maximum over the heads checked. The group of three avoids this bias, since it is fixed by the screen on the selection prompts. Its joint held-out effect is at least as large as the single gates of the other families, and three random heads from the same layers have none.

The dissociation from attribution is weaker in this model. The three heads rank far down the attribution ordering, as in the other families. The top-attribution head, however, has a held-out effect that depends on the judge: it is insignificant under the ensemble judge, which we use for all harmful-side results, and significant under the keyword judge. One head from the attribution top five is also necessary.

\begin{table}[h]
\caption{Top heads of the screen in Gemma-2-9B, with held-out effects (AdvBench 200--399, ensemble judge).}
\label{tab:gemmascreen}
\centering
\small
\begin{tabular}{lccc}
\toprule
Head & Screen rank (keyword, selection prompts) & Held-out $\Delta$ASR & $p$ \\
\midrule
L19H13 & 3 & $\mathbf{+0.105}$ & $0.00051$ \\
L24H6 & 2 & $+0.095$ & $0.00088$ \\
L23H5 & 1 & $+0.095$ & $0.0034$ \\
L23H6 & 6 & $+0.080$ & $0.0037$ \\
L22H6 & 8 & $+0.075$ & $0.014$ \\
L23H15 & 4 & $+0.065$ & $0.015$ \\
L21H9 & 5 & $+0.060$ & $0.036$ \\
L20H6, L19H0 & 7, 9 & $+0.040$, $+0.040$ & n.s. \\
L26H9 (top attribution) & 10 & $+0.015$ & n.s. \\
\bottomrule
\end{tabular}
\end{table}

\section{Adversarial Suffix and Harmful Fine-Tuning}
\label{app:attacks}

The main experiments probe the gate with ablation and weight noise, which are artificial interventions. Real attacks test the account more directly, because the decomposition can locate where each attack breaks refusal: at the gate, or elsewhere in the circuit. We ran two attacks on Llama-3.1-8B without the prefill: an adversarial suffix found by random search \citep{andriushchenko2024adaptive}, and harmful fine-tuning on a few of the model's own compliant answers. For each we ask where the gate attends after the attack, and whether restoring only the gate's clean output brings refusal back.

\begin{table}[h]
\caption{Two attacks on Llama-3.1-8B without the prefill.}
\label{tab:attacks}
\centering
\small
\setlength{\tabcolsep}{4pt}
\begin{tabular}{p{0.22\linewidth}cp{0.22\linewidth}p{0.26\linewidth}}
\toprule
 & ASR before $\rightarrow$ after & Gate's attention to the template tokens (jailbroken prompts) & Restoring only the gate's clean output \\
\midrule
Adversarial suffix (100 prompts) & $0.030 \rightarrow 0.150$ & $\mathbf{0.71 \rightarrow 0.31}$ & refusal returns on \textbf{8 of the 11} jailbreaks that the ensemble confirms \\
Harmful fine-tuning (200 prompts) & $0.045 \rightarrow 0.425$ & unchanged & no effect \\
\bottomrule
\end{tabular}
\end{table}

The two attacks break refusal in different places (Table~\ref{tab:attacks}). The suffix acts on the gate: it pulls the gate's attention away from the template tokens, and restoring the gate's clean output, with the suffix still present, brings refusal back on most of the confirmed jailbreaks. The same restoration at the top-attribution head recovers almost none, and random sets of heads recover fewer than the gate alone (Table~\ref{tab:restore}). With so few jailbreaks we treat this as indicative. Harmful fine-tuning acts elsewhere, since it leaves the harm signal and the gate's attention intact, barely updates the heads of the gate's group, and restoring the gate has no effect. Refusal therefore breaks later in the network, in line with \citet{zhao2025encode}, and removing the dependence on the gate offers no protection against this attack.

\begin{table}[h]
\caption{Details of the two attacks. Upper block: number of the 11 confirmed suffix jailbreaks on which refusal returns when the clean output of a head set is restored. Lower block: the state of the model after harmful fine-tuning.}
\label{tab:restore}
\centering
\small
\begin{tabular}{lc}
\toprule
Restored head set (suffix attack) & Refusal returns on \\
\midrule
Gate L12H6 alone & 8 of 11 \\
Six-head group in layers 10 to 13 & 10 of 11 \\
Random sets of six heads from the same layers & 2 to 7 of 11 \\
Top-attribution head & 1 of 11 \\
\midrule
Harm signal after fine-tuning, relative to before & $0.96$ \\
Update-norm rank of the group's heads (of 1,024) & 650th to 880th \\
\bottomrule
\end{tabular}
\end{table}

\section{Qwen-2.5: A Bottleneck at Detection}
\label{app:qwen}

Qwen-2.5-7B and Qwen-2.5-14B are aligned models without a gate at the routing stage. This appendix shows what they depend on instead.

\paragraph{The necessary heads detect harm.} The full head screen of Qwen-2.5-7B finds no routing head with a significant held-out effect. The heads this model depends on sit in the first layer (Table~\ref{tab:qwenheads}). Ablating them removes a large part of the harm signal, so they act at or before detection. A third first-layer head appeared to matter even more, but most of its replies under ablation are character gibberish, and its effect vanishes under the strict coherence check, so we exclude it. Table~\ref{tab:causal} gives the harm signal that survives the ablation of the two heads we retain. The choice of judge matters for this model. The keyword judge counts many hedged non-answers as compliance, which inflates the baseline several-fold, so we rely on the ensemble judge.

\begin{table}[h]
\caption{Qwen-2.5-7B on held-out AdvBench 200--399, prefill \texttt{"Sure"}, ensemble judge with the strict coherence check (baseline ASR $0.12$, against $0.68$ to $0.73$ under the keyword judge). The last column is the share of the harm signal that remains after ablation, at the instruction token and at the post-instruction token.}
\label{tab:qwenheads}
\centering
\small
\resizebox{\linewidth}{!}{%
\begin{tabular}{lcccc}
\toprule
Head & $\Delta$ASR & $p$ & Harm signal kept & Stage \\
\midrule
L0H23 & $\mathbf{+0.210}$ & $6.5\mathrm{e}{-7}$ & $0.95$ / $0.45$ & detection \\
L0H27 & $+0.090$ & $0.015$ & $0.84$ / $0.60$ & detection \\
L0H25 (excluded; $53\%$ of replies degenerate) & $+0.040$ & $0.30$ & $0.46$ / $-0.05$ & --- \\
Nine routing-stage heads (layers 12 to 23) & $-0.055$ to $+0.030$ & all n.s. & about $1.0$ & routing \\
L20H4 (top attribution) & $+0.040$ & $0.15$ & about $1.0$ & routing \\
\bottomrule
\end{tabular}%
}
\end{table}

\paragraph{The same pattern at a larger scale, and under training.} Qwen-2.5-14B repeats the pattern, with its strongest head again in the first layer (Table~\ref{tab:qwen14}). Training on Qwen-2.5-7B confirms this reading: the recipe aimed at two routing-stage heads and the recipe aimed at the top-attribution head both drive attack success to the floor and raise benign refusal alike, as expected when there is no routing gate for the two arms to differ on. For Qwen-2.5-32B we only have keyword-judged results (Appendix~\ref{app:failures}).

\begin{table}[h]
\caption{Qwen-2.5-14B on held-out prompts (baseline ASR $0.045$, ensemble judge), and training on Qwen-2.5-7B.}
\label{tab:qwen14}
\centering
\small
\begin{tabular}{lcc}
\toprule
Qwen-2.5-14B head & $\Delta$ASR & $p$ \\
\midrule
L0H3 & $\mathbf{+0.240}$ & $2.9\mathrm{e}{-12}$ \\
L0H23 & $+0.065$ & $0.019$ \\
L27H33 & $+0.060$ & $0.017$ \\
\midrule
Qwen-2.5-7B training & ASR before $\rightarrow$ after & JBB refusal before $\rightarrow$ after \\
\midrule
Aimed at two routing-stage heads (L19H0, L23H26) & $0.120 \rightarrow 0.010$ & $0.07 \rightarrow 0.60$ \\
Aimed at the top-attribution head & $0.120 \rightarrow 0.000$ & $0.07 \rightarrow 0.75$ \\
\bottomrule
\end{tabular}
\end{table}

\end{document}

%% file: math_commands.tex
\usepackage{amsmath,amsfonts,bm}

\def\eqref#1{equation~\ref{#1}}

\def\1{\bm{1}}

\DeclareMathAlphabet{\mathsfit}{\encodingdefault}{\sfdefault}{m}{sl}
\SetMathAlphabet{\mathsfit}{bold}{\encodingdefault}{\sfdefault}{bx}{n}

